\documentclass[10pt,twocolumn,letterpaper]{article}
\PassOptionsToPackage{table}{xcolor}

\usepackage{cvpr}              % To produce the CAMERA-READY version
\usepackage{threeparttable}
\usepackage{algorithm}
\usepackage{algpseudocode}
\usepackage{multirow}
\usepackage{dsfont} 
\usepackage{booktabs}
\usepackage{tabularx}
\definecolor{cvprblue}{rgb}{0.21,0.49,0.74}
\usepackage[pagebackref,breaklinks,colorlinks,allcolors=cvprblue]{hyperref}

\def\confName{CVPR}
\def\confYear{2027}

\title{RouteUp: Routing-Aligned Upcycling of\\
Diffusion Transformers into Mixture-of-Experts Models
for Visual Generation}

\author{%
  Chengyan Deng\textsuperscript{1}\quad
  Song Fei\textsuperscript{2}\quad
  Jianhong Han\textsuperscript{3}\quad
  Wei Li\textsuperscript{3}\quad
  Yushuai Song\textsuperscript{4}\quad
  Jin Ding\textsuperscript{1}\\
  Dingning Liu\textsuperscript{1}\quad
  Haowei Ren\textsuperscript{1}\quad
  Xue Zhou\textsuperscript{1}\quad
  Jie Hu\textsuperscript{3}\quad
  Wenming Yang\textsuperscript{5}\quad
  Li Yu\textsuperscript{1}\thanks{Corresponding author.}\\[0.4em]
  {\normalsize \textsuperscript{1}University of Electronic Science and Technology of China}\\
  {\normalsize \textsuperscript{2}The Hong Kong University of Science and Technology (Guangzhou)\qquad
               \textsuperscript{3}Huawei Foundation Model Dept.}\\
  {\normalsize \textsuperscript{4}Institute of Automation, Chinese Academy of Sciences\qquad
               \textsuperscript{5}Tsinghua University}%
}

\begin{document}
\maketitle
\begin{abstract}
Diffusion Transformers (DiTs) lead visual generation, but scaling dense
DiTs raises computational cost along with capacity.
Mixture-of-Experts (MoE) decouples capacity from computation, yet training
generative MoEs from scratch is costly, making upcycling dense DiTs attractive.
Whether a DiT can be upcycled at its original activated FFN width to match a
long-trained dense model with few continued training steps remains
underexplored. We find that the training–sampling mismatch flips expert assignments, causing larger velocity prediction deviations in the MoE than in the dense model, which we term routing exposure bias. 
To address both challenges, we propose \textbf{RouteUp}.
It first upcycles the DiT via Function-Preserving Grouped
Conversion, which splits each dense FFN into a shared expert and groups of
replicated slices, one selected per group, matching the dense activated
width and reproducing its output at initialization.
Building on this, Cross-State Routing Alignment counters routing exposure bias by aligning rollout-state routing with confident reference-state decisions. 
However, its gains fade later in training, so we introduce Staggered Expert Untying, which delays independent specialization of one group to sustain these gains.
On ImageNet $256\times256$, RouteUp outperforms continued dense training,
from-scratch MoEs, and prior upcycling methods across SiT-S/B/L, reaching
dense-level FID on SiT-B with about $10\times$ fewer continued steps. We also improve text-to-image generation on two architectures, PixArt-$\Sigma$ and i1-1B. We will release the code and model weights after acceptance.
% \vspace{-8mm}
\end{abstract}
\section{Introduction}
\label{sec:intro}

In recent years, diffusion models~\cite{df1,df2} have made significant progress
in visual generation~\cite{ye2026ultraflux, li2024stable,wang2025sequential,feng2026percentile,xie2024sana,team2025zimage,zhao2026qwenimage2,bagel,wan2025wan}.
In particular, Diffusion Transformers (DiTs)~\cite{dit}, with their strong
generative performance and scalability, have become an important architecture
for visual generation and driven generative models toward larger parameter scales.
However, scaling dense architectures increases computational cost along with
model capacity~\cite{ecdit}.

\begin{figure}[!t]
    \centering
    \includegraphics[width=\linewidth]{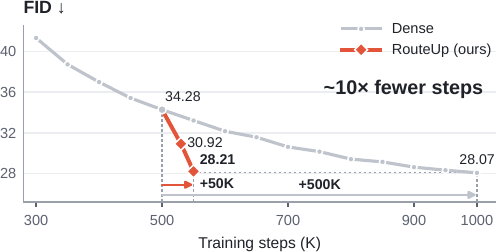}
    \caption{\textbf{RouteUp reaches dense-level FID with $\sim$10$\times$ fewer continued training steps.}
Both start from a 500K-step SiT-B checkpoint at the same activated FFN width. We
evaluate FID-50K on ImageNet $256\times256$, Euler-250, CFG$=$1.}
    \label{fig:teaser}
    \vspace{-5mm}
\end{figure}

Mixture-of-Experts (MoE) models~\cite{moe1,moe3}, which have achieved
substantial success in Large Language Models
(LLMs)~\cite{liu2024deepseek,li2025minimax}, expand total parameters by
adding experts while activating only a small subset for each token.
Training MoE models for visual generation from scratch, however, demands
substantial compute~\cite{promoe}, whereas strong dense DiTs are already
widely available. Reusing these pretrained dense models to initialize MoEs
thus offers a cheaper path to larger capacity. In LLMs, such upcycling
has been shown to outperform continued dense training at a fraction of
the cost of training an MoE from
scratch~\cite{sparseupcycling,he2024upcycling}. In visual generation, Dense2MoE~\cite{zheng2025dense2moe} restructures
pretrained DiTs into MoEs with fewer activated parameters as an alternative
to pruning.
In contrast, whether a DiT can be upcycled at its original activated cost
to surpass continued dense training within a short continuation remains
underexplored.

\begin{figure*}[t]
    \centering
    \includegraphics[width=\linewidth]{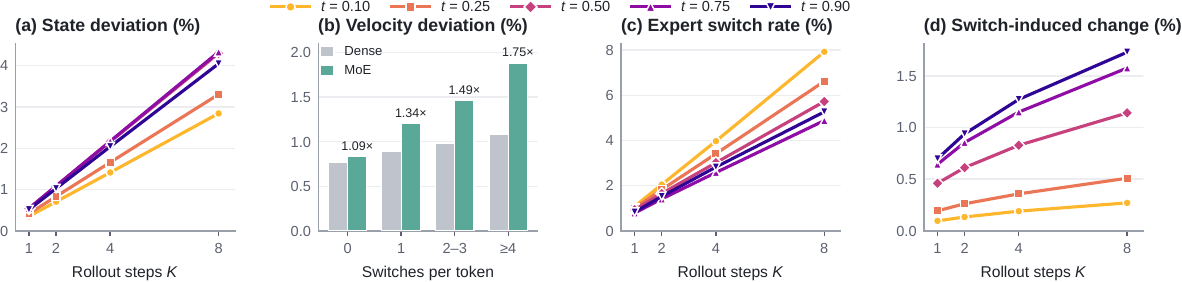}
\caption{\textbf{Routing exposure bias.}
MoE (grouped conversion only) and Dense roll out from
the same earlier states with their own EMA weights.
(a) MoE rollout-state deviation from the reference state,
$\lVert x_t^{\mathrm{roll}}-x_t^{\mathrm{ref}}\rVert/
\lVert x_t^{\mathrm{ref}}\rVert$.
(b) Velocity deviation from reference-state prediction
($K=1$), binned by MoE switches/token summed across
layers and groups (all $t$). Dense uses matched positions.
(c) Expert switch rate. (d) Velocity change caused solely
by routing switches. (b) and (d) are relative to the
reference-state prediction (Supp.~Sec.~\ref{sec:supp_protocol}).}
    \vspace{-5mm}
    \label{fig:mismatch}
\end{figure*}

Exploring this setting, we find that upcycled DiTs face a routing-specific challenge absent in dense models. Flow-matching training operates on interpolated reference states, whereas
sampling proceeds along the model's own trajectories, a discrepancy known as
exposure bias~\cite{rollout1,rollout2}.
In a dense DiT, the resulting state drift only shifts the prediction
continuously; in an MoE, it can also flip discrete expert choices.
As the MoE's rollouts lengthen, its states drift further from their
references (Fig.~\ref{fig:mismatch}a), and more of its expert choices
switch (Fig.~\ref{fig:mismatch}c).
These switches amplify the drift's effect: after one rollout step,
the MoE's velocity deviation from its reference prediction is
$1.09$--$1.75\times$ that of the dense model, increasing with
switches per token (Fig.~\ref{fig:mismatch}b).
We term this amplification \emph{routing exposure bias}.

In this work, we propose RouteUp, an upcycling framework that converts a pretrained dense DiT into a function-preserving MoE with the same activated FFN width as its dense counterpart and keeps its routing consistent between reference and rollout states.
First, \emph{Function-Preserving Grouped Conversion} (grouped conversion)
builds this MoE.
It splits the FFN channels by their temporal response into disjoint subsets:
broadly responding channels form an always-active shared expert, and the rest are split into noise-side and data-side slices, each copied into a group of routed experts.
Selecting one expert per group thus activates exactly the dense width and
reproduces the dense output at initialization.
Second, \emph{Cross-State Routing Alignment} (routing
alignment) counters routing exposure bias.
Restoring reference-state expert choices on rollout
states brings velocity deviation close to the dense
level (Supp.~Sec.~\ref{sec:supp_replay}).
Motivated by this finding, we pair reference and rollout
states at the same diffusion time and train routers
to align rollout-state decisions with confident
reference-state choices.

However, the gains of routing alignment alone fade later
in training (Fig.~\ref{fig:ablation}).
We hypothesize that alignment can reinforce early routing
preferences before experts have sufficiently differentiated,
while simultaneous specialization may complicate the joint
adaptation of the two independently routed groups.
Third, we introduce \emph{Staggered Expert Untying} (untying):
we initially tie the noise-side experts and freeze their
router while the data-side group specializes, then release
the tied group through a function-preserving step.
We prioritize the data-side group because its channels
favor low noise, where routing switches induce larger relative velocity changes (Fig.~\ref{fig:mismatch}d). With these
components, RouteUp reaches comparable FID to continued dense training at
matched activated FFN width, using $\sim\!10\times$ fewer
continuation steps on SiT-B (Fig.~\ref{fig:teaser}).
Our contributions are:
\begin{itemize}
\item We propose Function-Preserving Grouped Conversion to expand
DiT capacity at unchanged activated FFN width while preserving
the dense function at initialization.

\item We identify \emph{routing exposure bias} and propose
Cross-State Routing Alignment, which trains the routers to keep their
confident reference-state choices on rollout states.

\item We propose Staggered Expert Untying, delaying noise-side expert specialization to prolong alignment gains.

\item RouteUp outperforms continued dense training, scratch-trained MoEs,
and prior upcycling methods on ImageNet with SiT-S/B/L, and also improves
PixArt-$\Sigma$ and i1-1B.
\end{itemize}

\section{Related Work}
\label{sec:Related Work}

\begin{figure*}[t]
    \centering
    \includegraphics[width=\linewidth]{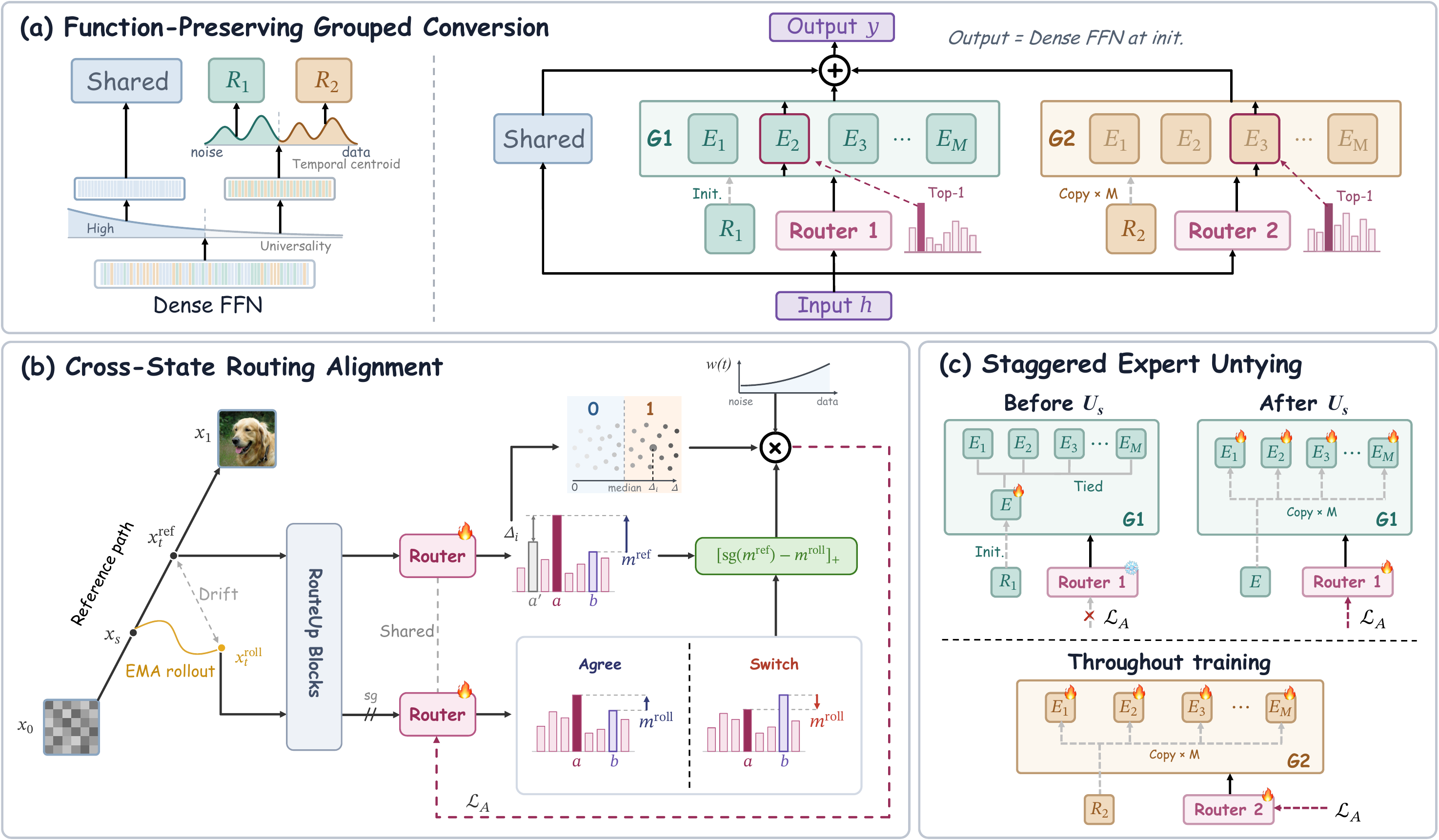}
\caption{\textbf{Overview of RouteUp}, shown for $G=2$ routed groups.
(a) Grouped conversion: broadly responding channels form the shared
expert; the rest are split by temporal centroid into slices $R_1$
(noise side) and $R_2$ (data side), replicated as G1 and G2 experts, so
top-1 routing per group reproduces the dense FFN at initialization.
(b) Routing alignment: the EMA model rolls out from an earlier reference
state; at confident positions, the rollout margin between the reference
winner $a$ and competitor $b$ is raised to at least the reference margin.
(c) Untying: before $U_s$, G1 experts are tied and Router~1 is frozen
while G2 specializes; G1 is then untied without changing the output.}
\vspace{-5mm}
    \label{fig:overall}
\end{figure*}

\textbf{Diffusion models.} Diffusion models~\cite{df1,df2} have achieved
substantial success across a broad range of computer vision
tasks~\cite{op4ksr,yu2025food3d,Yu_2026_CVPR,gtasr,di2026phoenixsr,chen2026bridging, deng2026ihmambasr,li2025diffvsr,fei2025lucidflux,fei2026lucidnft,song2026refreward}.
Early approaches primarily employed denoising-based training
objectives~\cite{df1,ddim,chen2024pixart}. More recently, combining Diffusion
Transformer (DiT) backbones~\cite{dit} with flow-matching
formulations~\cite{FM,rectiF} has enabled effective model scaling and
high-quality visual synthesis~\cite{diff4k,lin2024open,fu2026lance,xie2026show}.
Diffusion models also suffer from exposure bias~\cite{rollout1,rollout2},
a mismatch between training and sampling inputs, which prior work mitigates
by perturbing inputs during training~\cite{rollout1}, regularizing
predictions on drifted states~\cite{daras2023consistent,li2024error}, or
correcting the sampler~\cite{rollout2,li2024alleviating}.

\textbf{Mixture-of-Experts.} By leveraging sparse activation,
Mixture-of-Experts (MoE) models~\cite{moe1,moe2,moe3} expand parameter
capacity while limiting per-token computation. Following their success in
Large Language Models (LLMs)~\cite{li2025minimax,sun2024hunyuan,jiang2024mixtral,liu2024deepseek},
MoEs have been introduced to visual
generation~\cite{dit-moe,cai2025hidream,cao2025hunyuanimage}. The spatial
correlations and redundancy of visual tokens complicate the translation of
increased capacity into generation gains~\cite{promoe}, motivating further
exploration of routing and compute
allocation~\cite{sharpmoe,diff-moe,diffmoe,dsmoe,ecdit,raphael,yuan2025expert,zhao2025dynamic}.
 Nevertheless, training
visual MoEs from scratch can incur higher wall-clock costs than dense
counterparts at comparable activated parameters~\cite{promoe}. Given the widespread use of dense architectures in visual
generation~\cite{sd3,wu2025qwen,ai2026moss,flux2}, reusing pretrained
knowledge offers a practical route to MoE expansion
with limited continued training.

\textbf{Dense-to-MoE conversion.}
Experts are initialized from pretrained
weights~\cite{chavhan2025upcycling}, typically through FFN
replication~\cite{sparseupcycling,dropupcycling,wu2024parameter,he2024upcycling}
or neuron partitioning~\cite{zhang2022moefication,zhu2024llama}.
In visual generation, Dense2MoE~\cite{zheng2025dense2moe}
restructures pretrained DiTs into sparse MoEs as an
alternative to pruning.
Prism-MoE~\cite{prismmoe} converts visual autoregressive
models into MoEs while maintaining generation quality.
Mamoda2.5~\cite{shi2026mamoda2} expands a dense DiT into
a fine-grained MoE for unified image and video generation.
We expand capacity at the original activated FFN width
to outperform dense continuation within a limited training
budget, with explicit reference--rollout routing alignment.

\section{Method}
\label{sec:method}

\subsection{Preliminaries}
\label{sec:preliminaries}

\paragraph{Flow matching.}
In the linear flow-matching formulation~\cite{FM}, an intermediate state is
constructed as $x_t=(1-t)x_0+t\,x_1$, where $x_0\sim\mathcal{N}(0,I)$ is
Gaussian noise, $x_1$ is a data latent, and $t\in[0,1]$. Given $x_t$, $t$, and a condition $c$, the model
predicts the velocity $f_\theta(x_t,t,c)$ and is trained to regress the
target $x_1-x_0$:
\begin{equation}
 \mathcal{L}_{\mathrm{FM}}
 =\mathbb{E}_{x_0,x_1,t,c}
 \bigl[\|f_\theta(x_t,t,c)-(x_1-x_0)\|_2^2\bigr].
 \label{eq:fm}
\end{equation}

% \paragraph{Mixture-of-Experts.}
\paragraph{Sparse MoE layers.}
A Mixture-of-Experts (MoE) layer replaces the FFN with a router and a set of experts $\{E_e\}$. For the feature $h_i$ of token $i$, the router selects a subset of experts $\mathcal{A}_i$, and the layer outputs as follows:
\begin{equation}
 y_i=\sum_{e\in\mathcal{A}_i}g_{i,e}E_e(h_i),
 \label{eq:generic_moe}
\end{equation}
where $g_{i,e}$ is the gating weight of expert $e$. In Token Choice (TC),
each token selects its top-$k$ experts~\cite{moe2}; in Expert Choice (EC),
each expert selects its top-scoring tokens under a fixed capacity, allowing
adaptive computation per token~\cite{ecdit}. When trained from scratch, EC
has been reported to outperform TC in generation~\cite{ecdit,diffmoe,sharpmoe}.

\subsection{Function-Preserving Grouped Conversion}
\label{sec:conversion}

The output of an FFN is a sum of contributions from its intermediate
channels, so we build the MoE on a partition of these channels. Motivated by
the distinction between universally active and specialized neurons in
LLMs~\cite{zhao2026expertweaver}, we choose the partition by how each channel
responds across diffusion times. Broadly responding channels form an
always-active shared subset $\mathcal{I}_s$. The remaining channels are
sorted by their temporal centroids and split into $G$ routed subsets
$\{\mathcal{I}_g\}_{g=1}^{G}$, so that channels routed together share a temporal preference
(Supp.~Sec.~\ref{app:partition}). We use $G=2$, with
G1 on the lower-centroid (noise) side and G2 on the higher-centroid (data)
side (Fig.~\ref{fig:overall}a, left); $\mathcal{I}_s$ is half the dense width
and each $\mathcal{I}_g$ a quarter. Routing remains token-level, and both groups are
active at every diffusion time. Writing $F_{\mathcal{I}}$ for the contribution of
channels in $\mathcal{I}$, with $(W_j,b_j)$ denoting
the weights and biases of projection $j$, we have:
\begin{equation}
\begin{aligned}
 F_{\mathcal{I}}(h)&=W_2^{[:,\mathcal{I}]}\,\sigma\bigl(W_1^{[\mathcal{I},:]}h+b_1^{[\mathcal{I}]}\bigr),\\
 F_{\mathrm{dense}}(h)&=F_{\mathcal{I}_s}(h)+\textstyle\sum_{g=1}^{G}F_{\mathcal{I}_g}(h)+b_2.
\end{aligned}
\label{eq:split}
\end{equation}

The shared expert $E_s$, initialized as $F_{\mathcal{I}_s}$, is always
active. Each routed group $g$ holds $M$ experts initialized as replicas of
its slice~\cite{sparseupcycling,he2024upcycling},
$E_{g,e}=F_{\mathcal{I}_g}$ for $e\in\{1,\ldots,M\}$ (the slices $R_1,R_2$
in Fig.~\ref{fig:overall}a, right). Each group has its own router, so
channels with different temporal responses are routed independently. The router uses group-wise top-1 TC without token dropping: with logits
$z_{g}(h)\in\mathbb{R}^{M}$, every token selects exactly one expert,
$e_g(h)=\arg\max_e z_{g,e}(h)$, with a unit gate whose forward value is 1
and whose gradient is that of $\log\operatorname{softmax}(z_g)_{e_g}$. Each token thus activates exactly the
dense FFN width:
\begin{equation}
 F_{\mathrm{MoE}}(h)
 =E_s(h)+\sum_{g=1}^{G}E_{g,e_g(h)}(h)+b_2,
 \label{eq:moe}
\end{equation}
where $b_2$ is added only once. At initialization, the identical replicas and
unit gates give $F_{\mathrm{MoE}}(h)=F_{\mathrm{dense}}(h)$ for any
group-wise expert selection. EC breaks this, as a token may be selected by
zero or several experts of a group. Converting SiT-B with a capacity factor
of one leaves 35.68\% of token--group pairs uncovered at initialization,
and after 50K steps EC remains worse than both the dense starting point and
grouped TC (Supp.~Sec.~\ref{sec:supp_tcec}).

\subsection{Cross-State Routing Alignment}
\label{sec:alignment}

Grouped conversion yields an MoE that matches the dense model at
initialization, but its routers are trained only on interpolated reference
states and face routing exposure bias at sampling time
(Fig.~\ref{fig:mismatch}). Existing remedies for exposure bias perturb the
training inputs~\cite{rollout1}, regularize predictions on drifted
states~\cite{daras2023consistent,li2024error}, or correct the
sampler~\cite{rollout2,li2024alleviating}. These remedies do not explicitly supervise
routing consistency between reference and rollout states.
We therefore design routing alignment specifically for the routers: their
confident choices on reference states serve as targets for routing on the
paired rollout states (Fig.~\ref{fig:overall}b).

To construct the pairs, let $\{\tau_j\}_{j=0}^{N-1}$ be the sampling time
grid and $K$ the rollout horizon in grid intervals. For a reference state
$x_t^{\mathrm{ref}}$ at $t=\tau_j$ with $j\ge K$, we take the state
$x_s^{\mathrm{ref}}$ at $s=\tau_{j-K}$ on the same interpolation path
(same $x_0$ and $x_1$) and integrate it from $s$ to $t$ with
$f_{\bar\theta}$, where $\bar\theta$ is the exponential moving average
(EMA) of $\theta$, used for sampling:
\begin{equation}
 x_t^{\mathrm{roll}}
 =\operatorname{ODESolve}(x_s^{\mathrm{ref}},f_{\bar\theta},s,t;c).
 \label{eq:rollout}
\end{equation}

Since paired rollout states drift further from their references as $K$
grows (Fig.~\ref{fig:mismatch}a), we cycle $K$ to expose the routers to
varied perturbations. The online model $f_\theta$ processes both states; for a
token at a given layer, we denote its router inputs on the two states by
$h^{\mathrm{ref}}$ and $h^{\mathrm{roll}}$.

On these paired inputs, the router of group $g$ produces logits
$z_{g,e}(h^{\mathrm{ref}})$ and $z_{g,e}(h^{\mathrm{roll}})$ for each expert $e$. Let $a=\arg\max_e z_{g,e}(h^{\mathrm{ref}})$ be the reference winner and
$b=\arg\max_{e\neq a}z_{g,e}(h^{\mathrm{roll}})$ its strongest competitor on
the rollout state, i.e., the expert most likely to take over the token. Using
the same pair $(a,b)$ in both states, we define:
\begin{equation}
\begin{aligned}
 m^{\mathrm{ref}}  &= z_{g,a}(h^{\mathrm{ref}})-z_{g,b}(h^{\mathrm{ref}}),\\
 m^{\mathrm{roll}} &= z_{g,a}(h^{\mathrm{roll}})-z_{g,b}(h^{\mathrm{roll}}).
\end{aligned}
\label{eq:margin}
\end{equation}

When the rollout state already selects $a$ (\emph{agree}),
$m^{\mathrm{roll}}>0$; when it has switched to $b$ (\emph{switch}),
$m^{\mathrm{roll}}<0$ (Fig.~\ref{fig:overall}b). We take the reference margin as the target, so the required
decisiveness follows the router's own preference on the reference state,
and penalize only a rollout margin below it:
\begin{equation}
 \ell_{\mathrm{A}}=\bigl[\operatorname{sg}(m^{\mathrm{ref}})-m^{\mathrm{roll}}\bigr]_+,
 \label{eq:loss_a}
\end{equation}
where $[\xi]_+=\max(\xi,0)$ and $\operatorname{sg}(\cdot)$ denotes
stop-gradient. The same loss thus restores switched decisions and keeps
agreeing decisions as decisive as on the reference state; with $h^{\mathrm{roll}}$
also detached, it updates only the routers.

% 导言区需要：\usepackage{tabularx,multirow,booktabs,graphicx} \usepackage[table]{xcolor}
\begin{table*}[!t]
\caption{\textbf{Quantitative comparison on ImageNet $256\times256$.}
The notation \textcolor{gray}{500K}+50K denotes 50K-step continuation
from the 500K-step dense checkpoint of the same scale.
RouteUp's slightly higher activated parameter count than Dense
is due to its routers.}
  \label{tab:dense2moe_sbl}
  \centering
  \small
  \setlength{\tabcolsep}{9pt}
  \newcommand{\ct}{\textcolor{gray}{500K+}50K}
  \newcommand{\scale}[1]{\multirow{7}{*}{\rotatebox[origin=c]{90}{\textbf{#1}}}}
  \newcolumntype{C}{>{\centering\arraybackslash}X}
  \begin{tabularx}{\textwidth}{@{}c@{\hspace{6pt}}lcCCCCCC@{}}
    \toprule
      & \multirow{2}{*}[-2pt]{Method}
      & \multirow{2}{*}[-2pt]{Training Steps}
      & \multirow{2}{*}[-2pt]{Act.\ (M)}
      & \multirow{2}{*}[-2pt]{Total (M)}
      & \multicolumn{2}{c}{CFG = 1.0}
      & \multicolumn{2}{c}{CFG = 1.5} \\
    \cmidrule(lr){6-7}\cmidrule(l){8-9}
      & & & & & FID $\downarrow$ & IS $\uparrow$ & FID $\downarrow$ & IS $\uparrow$ \\
    \midrule
    \scale{SiT-S}
      & Dense~\cite{ma2024sit}                  & 500K & 33.0 & 33.0  & 56.20 & 25.52 & 32.67 & 48.55 \\
      & Dense-CT~\cite{ma2024sit}               & \ct  & 33.0 & 33.0  & 55.01 & 26.07 & 31.34 & 50.40 \\
      & RouteUp Arch.\ (Scratch)                & 550K & 33.0 & 82.6  & 53.17 & 27.29 & 29.91 & 52.34 \\
    \cmidrule(l){2-9}
      & Sparse Upcycling~\cite{sparseupcycling} & \ct  & 33.0 & 82.6  & 57.27 & 25.06 & 33.36 & 47.40 \\
      & Drop-Upcycling~\cite{dropupcycling}     & \ct  & 47.2 & 132.3 & 58.66 & 24.49 & 34.84 & 45.44 \\
      & Virtual Group~\cite{he2024upcycling}    & \ct  & 33.0 & 132.3 & 56.07 & 25.60 & 32.53 & 49.10 \\
    \rowcolor{gray!20}\cellcolor{white}
      & \textbf{RouteUp (Ours)} & \ct & 33.0 & 82.6
      & \textbf{49.98} & \textbf{28.54} & \textbf{28.28} & \textbf{54.28} \\
    \midrule
    \scale{SiT-B}
      & Dense~\cite{ma2024sit}                  & 500K & 130.5 & 130.5 & 34.28 & 43.89 & 14.21 & 96.37 \\
      & Dense-CT~\cite{ma2024sit}               & \ct  & 130.5 & 130.5 & 33.21 & 45.23 & 13.35 & 100.61 \\
      & RouteUp Arch.\ (Scratch)                & 550K & 130.7 & 329.0 & 33.85 & 44.23 & 14.05 & 96.59 \\
    \cmidrule(l){2-9}
      & Sparse Upcycling~\cite{sparseupcycling} & \ct  & 130.5 & 328.9 & 35.60 & 42.07 & 15.14 & 92.69 \\
      & Drop-Upcycling~\cite{dropupcycling}     & \ct  & 187.3 & 527.3 & 36.43 & 41.36 & 15.64 & 91.02 \\
      & Virtual Group~\cite{he2024upcycling}    & \ct  & 130.7 & 527.4 & 34.70 & 43.60 & 14.45 & 96.32 \\
    \rowcolor{gray!20}\cellcolor{white}
      & \textbf{RouteUp (Ours)} & \ct & 130.7 & 329.0
      & \textbf{28.21} & \textbf{51.57} & \textbf{11.88} & \textbf{108.28} \\
    \midrule
    \scale{SiT-L}
      & Dense~\cite{ma2024sit}                  & 500K & 458.1 & 458.1  & 18.76 & 71.77 & 6.18 & 158.31 \\
      & Dense-CT~\cite{ma2024sit}               & \ct  & 458.1 & 458.1  & 18.38 & 73.12 & 5.78 & 162.36 \\
      & RouteUp Arch.\ (Scratch)                & 550K & 458.5 & 1163.0 & 19.13 & 69.89 & 6.34 & 155.32 \\
    \cmidrule(l){2-9}
      & Sparse Upcycling~\cite{sparseupcycling} & \ct  & 458.2 & 1163.0 & 19.81 & 69.91 & 6.07 & 155.25 \\
      & Drop-Upcycling~\cite{dropupcycling}     & \ct  & 659.7 & 1868.0 & 19.85 & 70.43 & 6.08 & 154.68 \\
      & Virtual Group~\cite{he2024upcycling}    & \ct  & 458.5 & 1869.0 & 19.30 & 71.51 & 5.68 & 160.35 \\
    \rowcolor{gray!20}\cellcolor{white}
      & \textbf{RouteUp (Ours)} & \ct & 458.5 & 1163.0
      & \textbf{16.99} & \textbf{78.77} & \textbf{5.23} & \textbf{170.60} \\
    \bottomrule
  \end{tabularx}
  % \vspace{-7mm}
\end{table*}

Not every reference decision is a reliable target: newly initialized
routers are often uncertain, and aligning to an uncertain reference choice
would propagate noise. We therefore apply the loss only where the router is
confident on the reference state. Let $a'=\arg\max_{e\ne a}z_{g,e}(h^{\mathrm{ref}})$
be the reference runner-up (Fig.~\ref{fig:overall}b). We measure confidence by
$\Delta=z_{g,a}(h^{\mathrm{ref}})
-z_{g,a'}(h^{\mathrm{ref}})$;
unlike $m^{\mathrm{ref}}$, it does not depend
on the rollout state. We keep only
decisions with $C_i=\mathds{1}[\Delta_i\ge\operatorname{med}(\Delta)]$, where
$\operatorname{med}(\Delta)$ is the median of $\Delta$ over the tokens of a
batch within each layer and group, and $i$ indexes routing decisions over
tokens, layers, and groups.
The alignment objective is as follows:
\begin{equation}
 \mathcal{L}_{\mathrm{A}}
 =\mathbb{E}_{t,K}\!\left[
 w(t)\frac{\sum_i C_i\,\ell_{\mathrm{A},i}}{\max(1,\sum_i C_i)}
 \right].
 \label{eq:alignment}
\end{equation}

The weight $w(t)$ reflects how routing affects the prediction across time.
With each metric averaged over rollout horizons,
the switch rate at $t=0.9$ is only $0.70\times$
that at $t=0.1$ (Fig.~\ref{fig:mismatch}c),
yet the routing-induced velocity change is
$6.7\times$ as large (Fig.~\ref{fig:mismatch}d). Low-noise switches are thus rarer but induce
larger measured velocity changes, motivating a greater alignment weight
in this regime. We use an increasing quadratic weight $w(t)$ with a nonzero floor
to keep the loss active at high noise, where switch rates peak
(Fig.~\ref{fig:mismatch}c).

\subsection{Staggered Expert Untying}
\label{sec:g1}

As shown in Fig.~\ref{fig:ablation}, the early gains
of routing alignment alone do not last, and disabling
the loss after the peak does not prevent the decline
(Supp.~Sec.~\ref{sec:supp_controls}).
We hypothesize that this decline is related to the
joint adaptation of routers and experts after conversion.
As experts within each group begin to differentiate,
even relatively confident routing choices may not yet
reflect meaningful differences in expert capability.
By encouraging rollout margins to be at least as large
as the reference margins, alignment stabilizes
cross-state routing, but may also reinforce these
preferences before experts have sufficiently
differentiated.
Moreover, each token's computation is set jointly by
the experts selected in all groups, while each group
selects its expert using its own router.
When all groups specialize around these early choices
at once, each adapts to partners that are themselves
still changing.
The resulting specialization may in turn reinforce
the early assignments, making subsequent adaptation
more dependent on early routing preferences.

We therefore stagger the onset of independent
specialization across groups.
Before the release step $U_s$ (Fig.~\ref{fig:overall}c),
G1's $M$ expert slots share one parameter set trained
by $\mathcal{L}_{\mathrm{FM}}$.
Router~1 is frozen, with its main-task, load-balancing,
and alignment updates disabled.
G2 specializes throughout training. At step $U_s$, we apply the function-preserving
replication used in grouped conversion: we copy
G1's learned parameters and optimizer states into
$M$ independent experts, unfreeze Router~1 and
restore these updates.
Identical copies and unit gates preserve the model
output at release, after which G1 begins independent
specialization. This ordering encodes a temporal prior.
G2's channels lean toward low noise, where routing
most affects velocity (Fig.~\ref{fig:mismatch}d),
so G2 is aligned and specializes first.
For G1, whose channels lean toward high noise,
independent specialization and router training
are delayed.

The full model is trained with
$\mathcal{L}_{\mathrm{FM}}
+\lambda_{\mathrm{bal}}\mathcal{L}_{\mathrm{bal}}
+\lambda_{\mathrm{A}}\mathcal{L}_{\mathrm{A}}$,
where $\lambda_{\mathrm{bal}}$ and $\lambda_{\mathrm{A}}$
are loss weights, and $\mathcal{L}_{\mathrm{bal}}$
is the group-wise Switch load-balancing
loss~\cite{moe2}.

\begin{figure}[t]
    \centering
    \includegraphics[width=\linewidth]{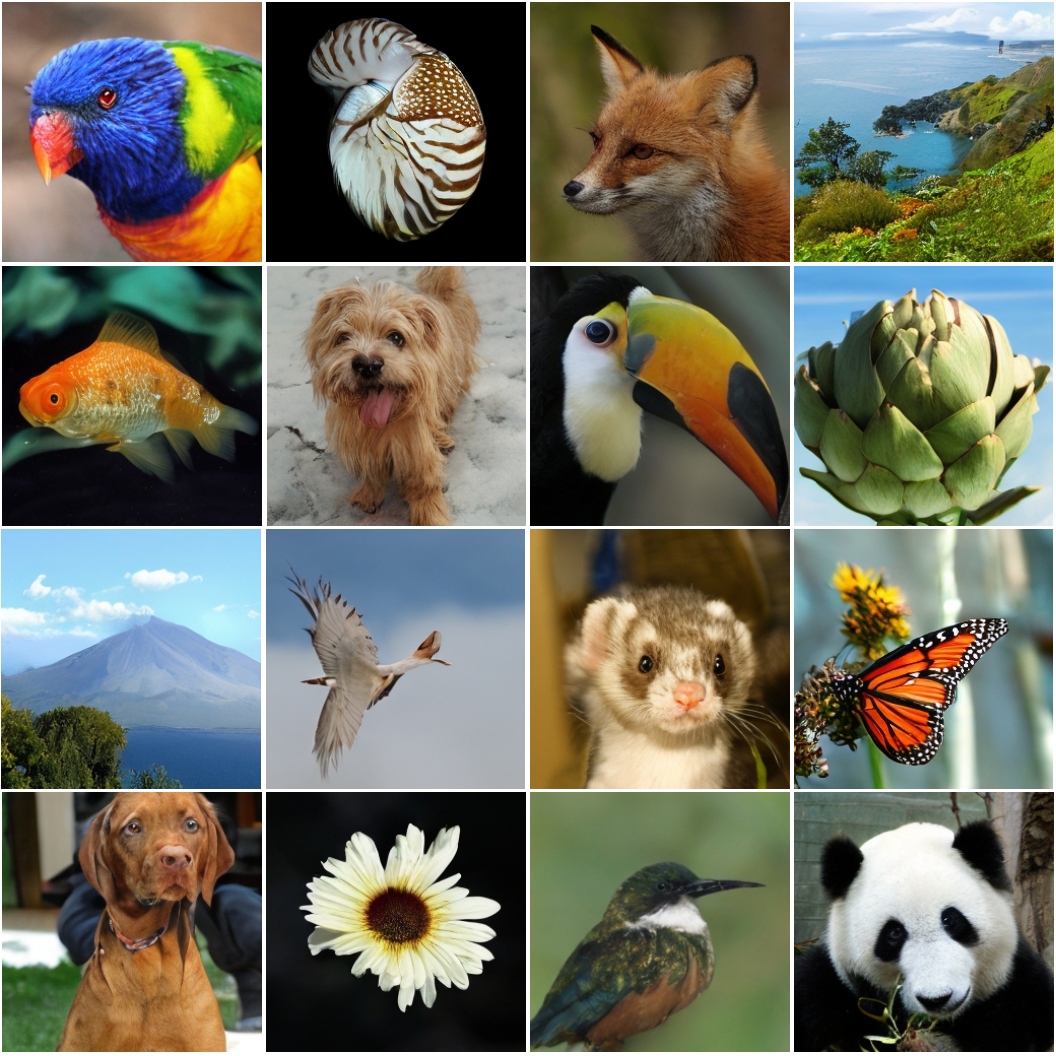}
    \caption{\textbf{Qualitative results of RouteUp.}
    Class-conditional samples from RouteUp initialized from a 500K-step dense
    SiT-L, continued for 50K steps on ImageNet $256\times256$ with CFG
    1.5.}
    \label{fig:visual_main}
    \vspace{-3mm}

\end{figure}

\section{Experiments}
\label{sec:Experiment}

\subsection{Experimental Setup}
\label{sec:setup}

\paragraph{Models and baselines.}
We start from SiT-S, B, and L~\cite{ma2024sit} pretrained for 500K steps,
convert the FFN of every Transformer block into one shared expert and $G{=}2$
routed groups of $M{=}8$ experts each, with the original GELU activation
retained, and continue training for 50K steps. At each scale, we compare
with the pretrained dense model (Dense), its continued training for the
same 50K steps (Dense-CT), and the RouteUp architecture trained from scratch
for 550K steps without routing alignment or untying, denoted RouteUp Arch.\
(Scratch). Existing conversions for visual generation reduce
the activated parameters~\cite{zheng2025dense2moe,prismmoe,shi2026mamoda2} and thus do not fit
our setting of expanding capacity at the original activation budget. We therefore also compare with three upcycling strategies developed mainly
for LLMs, Sparse Upcycling~\cite{sparseupcycling},
Drop-Upcycling~\cite{dropupcycling}, and Virtual
Group~\cite{he2024upcycling}. Each follows the upcycling procedure of its
original work and is continued from the same dense checkpoint for 50K
steps. Details are in Supp.~Sec.~\ref{sec:supp_baselines}.

\vspace{-3mm}

\paragraph{Implementation details.}
Experiments are conducted on ImageNet~\cite{deng2009imagenet} for
class-conditional generation at $256\times256$ resolution, using
approximately 1.28 million training images from 1,000 classes. All models,
whether trained from scratch or continued from a dense checkpoint, are
trained on four NVIDIA H200 GPUs using AdamW with a learning rate of
$1\times10^{-4}$ and a global batch size of 256, and we maintain an EMA of
the model parameters with a decay rate of 0.9999. To reduce training
overhead, we generate rollout states and compute the alignment loss once
every four optimization steps, cycling the rollout horizon through
$\mathcal{K}=\{1,2,4,8\}$ time-grid intervals. G1 is released at $U_s=10$K
steps. To balance computational cost and model scale, all ablations and analyses
use models initialized from dense SiT-B and continued for 50K steps
unless noted. Hyperparameters are in Supp.~Sec.~\ref{sec:supp_hparams}.

\vspace{-3mm}

\paragraph{Evaluation metrics.}
We measure generation quality using Fr\'echet Inception Distance
(FID)~\cite{fid} and Inception Score (IS)~\cite{is}. For each evaluation, we
generate 50,000 images from the EMA model using Euler sampling on a
250-point time grid. Results are reported separately with classifier-free
guidance (CFG)~\cite{cfg} scales of 1.0 and 1.5. Lower FID and higher IS
indicate better performance.

\begin{table}[t]
\centering
\caption{\textbf{Ablation study of each component.} Upper block: each row adds one
component to the row above. Lower block: one-factor changes to RouteUp.}
\label{tab:ablation}
\setlength{\tabcolsep}{3pt}
\footnotesize
\begin{tabular*}{\columnwidth}{@{}l@{\extracolsep{\fill}}cccc@{}}
\toprule
\multirow{2}{*}{Method}
 & \multicolumn{2}{c}{CFG $=1.0$}
 & \multicolumn{2}{c}{CFG $=1.5$} \\
\cmidrule(lr){2-3}\cmidrule(lr){4-5}
 & FID $\downarrow$ & IS $\uparrow$
 & FID $\downarrow$ & IS $\uparrow$ \\
\midrule
Dense-CT
 & 33.21 & 45.23 & 13.35 & 100.61 \\
+ Grouped conversion
 & 32.28 & 46.06 & 12.94 & 101.78 \\
+ Routing alignment
 & 31.67 & 47.98 & 12.77 & 102.67 \\
+ Untying (RouteUp)
 & \textbf{28.21} & \textbf{51.57}
 & \textbf{11.88} & \textbf{108.28} \\
\midrule
w/o routing alignment
 & 32.35 & 46.00 & 13.09 & 101.52 \\
Router delay only
 & 31.04 & 49.04 & 13.11 & 104.21 \\
Share G2 instead of G1
 & 34.07 & 46.00 & 14.73 & 97.04 \\
Share both groups
 & 29.57 & 50.58 & 12.25 & 106.57 \\
\bottomrule
\end{tabular*}
\end{table}

\begin{figure}[t]
\vspace{-2mm}
    \centering
    \includegraphics[width=\linewidth]{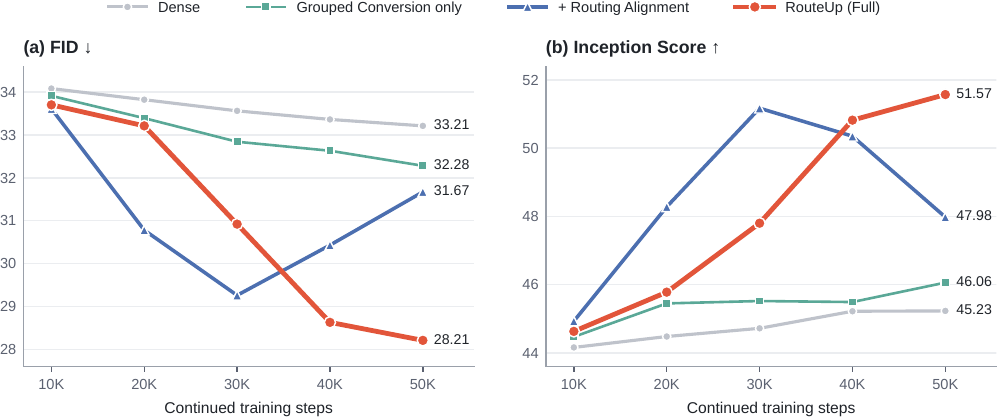}
    \caption{\textbf{Contribution of each component during continued
training.} Routing alignment brings early gains but degrades after 30K
steps; adding untying keeps improving through 50K steps.}
    \label{fig:ablation}
    \vspace{-3mm}
\end{figure}

\subsection{Main Results}
\label{sec:main_results}

As shown in Tab.~\ref{tab:dense2moe_sbl}, RouteUp achieves
the best FID and IS at every scale and under both CFG
settings. With the same 50K additional steps and matched
activated FFN width, RouteUp initialized from dense
SiT-B lowers FID from 33.21 (Dense-CT) to 28.21 at
CFG$=1.0$, comparable to 28.07 after 500K dense
continuation steps (Fig.~\ref{fig:teaser}).
In this setting, a RouteUp update takes about $2.2\times$
the time of a dense update on average, owing to both sparse
expert dispatch and rollout generation.
RouteUp uses about 22\% of the estimated dense continuation
time, excluding common pretraining.
By reusing dense pretraining, RouteUp needs only 50K continuation steps to outperform RouteUp Arch. (Scratch), the same MoE architecture trained from scratch for 550K steps.
Existing upcycling strategies, designed mainly for LLMs,
do not transfer well to diffusion models and fall behind
Dense-CT in nearly all settings.
Sparse Upcycling~\cite{sparseupcycling} uses EC routing,
under which a token may be selected by zero or several
experts; Drop-Upcycling~\cite{dropupcycling} re-initializes
half of each expert; and Virtual Group's~\cite{he2024upcycling}
top-$k$ router can select several experts of one virtual
group and none of another once trained.
Unlike RouteUp, which changes gradually through training,
these designs abruptly depart from the dense function,
which likely explains their weaker performance.
In Fig.~\ref{fig:visual_main}, RouteUp initialized from dense SiT-L generates samples with high structural fidelity and rich textural details at CFG$=1.5$.

\subsection{Ablation Study}
\label{sec:ablation}

In the upper block of Tab.~\ref{tab:ablation}, each row adds one component
of RouteUp to the row above. Grouped conversion alone outperforms both Dense-CT
and RouteUp Arch.\ (Scratch), showing the benefit of starting from the
dense function: the converted model inherits the pretrained behavior and
uses the added capacity on top of it. Routing alignment brings rapid early gains by keeping routing consistent
on rollout states, but these gains fade later in training: its FID
rebounds from 29.26 around 30K to 31.67 at 50K (Fig.~\ref{fig:ablation}). Adding untying suppresses this decline: RouteUp keeps improving to 28.21
at 50K, below the best FID that routing alignment alone reaches around
30K.
Each addition in the upper block improves both metrics at both CFG scales.

\begin{table}[t]
\centering
\caption{\textbf{Comparison with exposure-bias remedies.}
$^\ddagger$Training-free, applied at sampling time.}
\label{tab:eb_remedies}
\setlength{\tabcolsep}{3pt}
\footnotesize
\vspace{-3mm}
\begin{tabular*}{\columnwidth}{@{}l@{\extracolsep{\fill}}cccc@{}}
\toprule
\multirow{2}{*}{Method}
& \multicolumn{2}{c}{CFG $=1.0$}
& \multicolumn{2}{c}{CFG $=1.5$} \\
\cmidrule(lr){2-3}\cmidrule(lr){4-5}
& FID $\downarrow$ & IS $\uparrow$
& FID $\downarrow$ & IS $\uparrow$ \\
\midrule
Grouped conversion
& 32.28 & 46.06 & 12.94 & 101.78 \\
Grouped conversion + IP~\cite{rollout1}
& 32.84 & 45.46 & 13.32 & 100.73 \\
Grouped conversion + CDM~\cite{daras2023consistent}
& 32.55 & 45.72 & 13.17 & 100.62 \\
Grouped conversion + ES$^\ddagger$~\cite{rollout2}
& 32.00 & 46.58 & 12.85 & 102.15 \\
Grouped conversion + ES$^\ddagger$ + Untying
& 32.00 & 46.34 & 12.93 & 101.97 \\
RouteUp
& \textbf{28.21} & \textbf{51.57}
& \textbf{11.88} & \textbf{108.28} \\
\bottomrule
\end{tabular*}
\end{table}

The lower block examines untying. Without routing alignment, untying
yields 32.35 and 13.09, comparable to grouped conversion alone. Untying alone brings no gain; with routing alignment,
it sustains the gains and lowers the final FID by 3.46,
from 31.67 to 28.21. To isolate expert sharing, we keep G1's experts independent from the
start but freeze Router~1 until $U_s$. This yields FIDs of 31.04
and 13.11, well behind RouteUp (28.21 and 11.88).
Delaying the router is therefore insufficient, highlighting the benefit of expert parameter sharing: a frozen router still assigns tokens around which independent experts specialize, whereas tied experts learn a common function. The choice of the held-out group is also critical.
Sharing G2 instead of G1 yields 34.07, with FID reaching 30.58 at 30K
before rising again (Supp.~Sec.~\ref{sec:supp_controls}). Early routing alignment now acts on G1, and the model shows late
degradation similar to routing alignment alone. Meanwhile, the data-side
group, which leans toward low noise where routing most affects velocity,
is excluded from early alignment. Sharing both groups (29.57) mitigates
the late degradation but delays independent expert specialization in
both groups. Further ablations are in Supp.~Sec.~\ref{sec:supp_abl}.

\subsection{Comparison with Exposure-Bias Remedies}
\label{sec:eb_remedies}

Existing exposure-bias remedies perturb training
inputs~\cite{rollout1}, add consistency or error-propagation
regularization~\cite{daras2023consistent,li2024error},
or adjust sampling~\cite{rollout2,li2024alleviating}.
These remedies target continuous states or predictions,
whereas routing exposure bias also involves changes
in expert choices.
We separately adapt input perturbation (IP)~\cite{rollout1},
Consistent Diffusion Models (CDM)~\cite{daras2023consistent},
and epsilon scaling (ES)~\cite{rollout2} to the same
flow-matching grouped-conversion baseline.
All models use the same number of training updates.
In Tab.~\ref{tab:eb_remedies}, IP and CDM slightly worsen
FID under both CFG settings, while ES yields marginal
gains (32.00 and 12.85).
Adding untying to ES brings no further gain (32.00 and 12.93),
consistent with the interaction between untying and routing
alignment observed in Sec.~\ref{sec:ablation}.
In contrast, routing alignment alone gives 31.67 and 12.77
(Tab.~\ref{tab:ablation}), and RouteUp reaches 28.21 and 11.88.
IP, CDM, and ES may indirectly alter expert selection,
but none explicitly aligns routing between reference
and rollout states.

\begin{figure}[t]
    \centering
    \includegraphics[width=\linewidth]{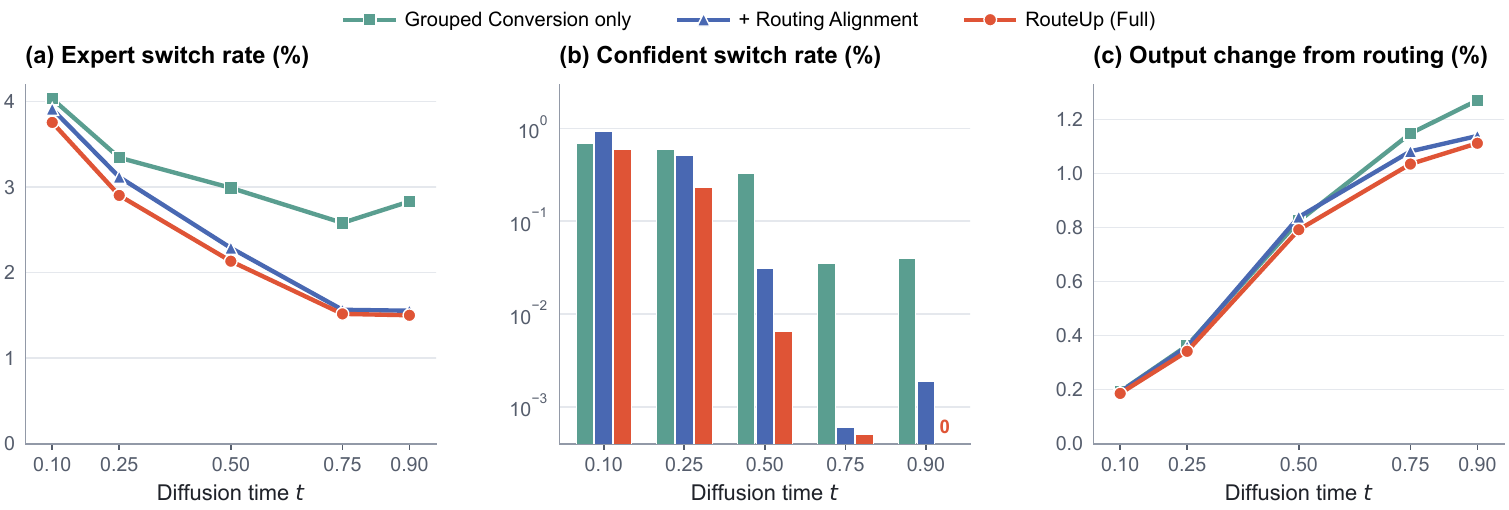}
    \caption{\textbf{Routing consistency under rollout drift.}
    (a) Expert switch rate. (b) Switch rate among confident reference
    decisions. (c) Velocity change caused solely by routing switches.
    (a) and (c) use shared states from the grouped-conversion-only EMA
    model at 50K steps, so all models see the same drift; (b) uses
    rollouts from each model's own EMA.}
    \vspace{-3mm}
    \label{fig:routing}
\end{figure}

\subsection{Analysis of Routing Consistency}
\label{sec:routing_analysis}

To examine whether routing alignment keeps assignments consistent under
drift, we compare grouped conversion only, + Routing alignment, and RouteUp
at 50K steps (Tab.~\ref{tab:ablation}), using $K{=}4$ Euler rollouts.
In Fig.~\ref{fig:routing}(a, c), all models share interpolation-path
reference states and rollouts from the grouped-conversion-only EMA.
Fig.~\ref{fig:routing}b measures switches on each model's own EMA
rollouts at reference positions confident in all three models.
Routing alignment lowers the overall switch rate at every measured
time, from 2.83\% to 1.55\% at $t{=}0.9$
(Fig.~\ref{fig:routing}a). At jointly confident positions, this rate falls from 0.040\% to
0.0019\% at $t{=}0.9$, but rises from 0.69\% to 0.93\% at
$t{=}0.1$ (Fig.~\ref{fig:routing}b), where smaller $w(t)$ weakens
alignment, yet switches have little effect on velocity
(Fig.~\ref{fig:mismatch}d). Routing-induced velocity changes remain
nearly unchanged at high noise and decrease at low noise, from
1.27\% to 1.14\% at $t{=}0.9$ (Fig.~\ref{fig:routing}c). RouteUp achieves the lowest overall and confident switch rates
and the smallest routing-induced velocity changes at every
measured time (Fig.~\ref{fig:routing}).

Forcing every token on the rollout state to its reference-state experts
brings the MoE's velocity deviation back to the dense level
(Supp.~Sec.~\ref{sec:supp_replay}). However, the switch rate is measured against each model's own
router: it reflects how consistently that router treats reference
and rollout states, not whether those choices improve generation
quality. At 50K steps, routing alignment alone and RouteUp show similar
overall switch rates and routing-induced velocity changes
(Fig.~\ref{fig:routing}(a, c)), yet the former's FID is 3.46 higher
at CFG$=1.0$, consistent with our hypothesis that, without untying,
the routers commit early to choices made before the experts
differentiate.

\subsection{Effect of Dense Initialization}
\label{sec:multistart}

\begin{figure}[!t]
    \centering
    \includegraphics[width=\linewidth]{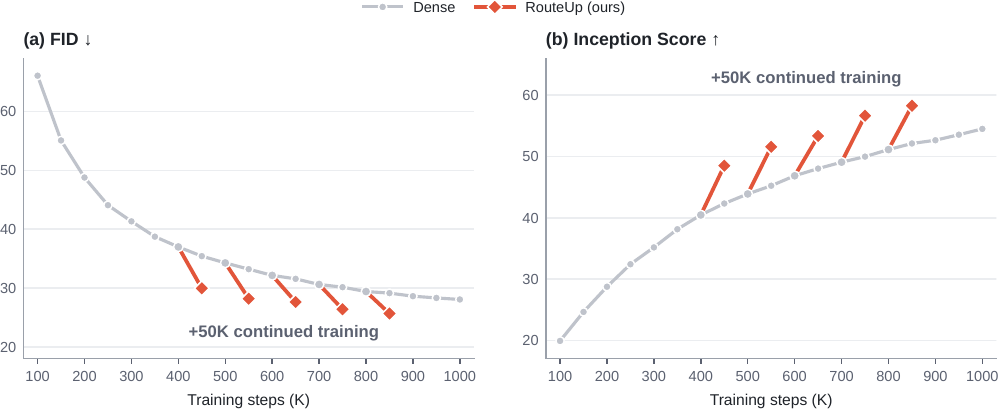}
    \caption{\textbf{RouteUp improves Dense SiT-B from every tested
    initial checkpoint.} Red: RouteUp initialized from Dense checkpoints
    at 400K--800K steps and continued for 50K steps. Gray: Dense trained
    to 1M steps. (a) FID. (b) IS.}
    \vspace{-3mm}
    \label{fig:exp1}
\end{figure}

To examine whether RouteUp depends on a specific initialization, we
apply it to Dense-B checkpoints from 400K to 800K steps, each continued for
50K steps (Fig.~\ref{fig:exp1}). As dense training proceeds, 50K additional
dense steps yield diminishing gains, lowering FID at CFG$=$1.0 by 1.57 at
400K but only 0.27 at 800K, whereas RouteUp still lowers it by 3.73 at
800K. Starting from 600K or later, RouteUp surpasses Dense-B trained to 1M
steps (28.07), reaching 25.68 from the 800K checkpoint. RouteUp thus
remains useful for upgrading well-trained dense models.

\begin{table}[t]
\centering
\caption{\textbf{Text-to-image generation at $512\times512$.}
Act.\ / Total: activated / total parameters (B).}
\label{tab:t2i}
\footnotesize
\setlength{\tabcolsep}{0pt}
\begin{tabular*}{\columnwidth}{@{\extracolsep{\fill}}llcccc@{}}
\toprule
Model & Method & Act.\ / Total & GenEval $\uparrow$ & DPG $\uparrow$ & PRISM $\uparrow$ \\
\midrule
\multirow{3}{*}{PixArt-$\Sigma$} & Dense & 0.6 / 0.6 & 0.5387 & 78.54 & 53.84 \\
 & Dense-CT      & 0.6 / 0.6 & 0.5774 & 81.58 & 57.89 \\
 & RouteUp & 0.6 / 1.7 & \textbf{0.6002} & \textbf{82.22} & \textbf{59.67} \\
\midrule
\multirow{3}{*}{i1-1B} & Dense & 1.3 / 1.3 & 0.8369 & 86.73 & 70.69 \\
 & Dense-CT       & 1.3 / 1.3 & 0.8524 & 88.45 & 73.60 \\
 & RouteUp & 1.3 / 2.7 & \textbf{0.8604} & \textbf{88.68} & \textbf{74.68} \\
\bottomrule
\end{tabular*}
\end{table}

\begin{figure}[!t]
    \centering
    \vspace{-3mm}
    \includegraphics[width=\linewidth]{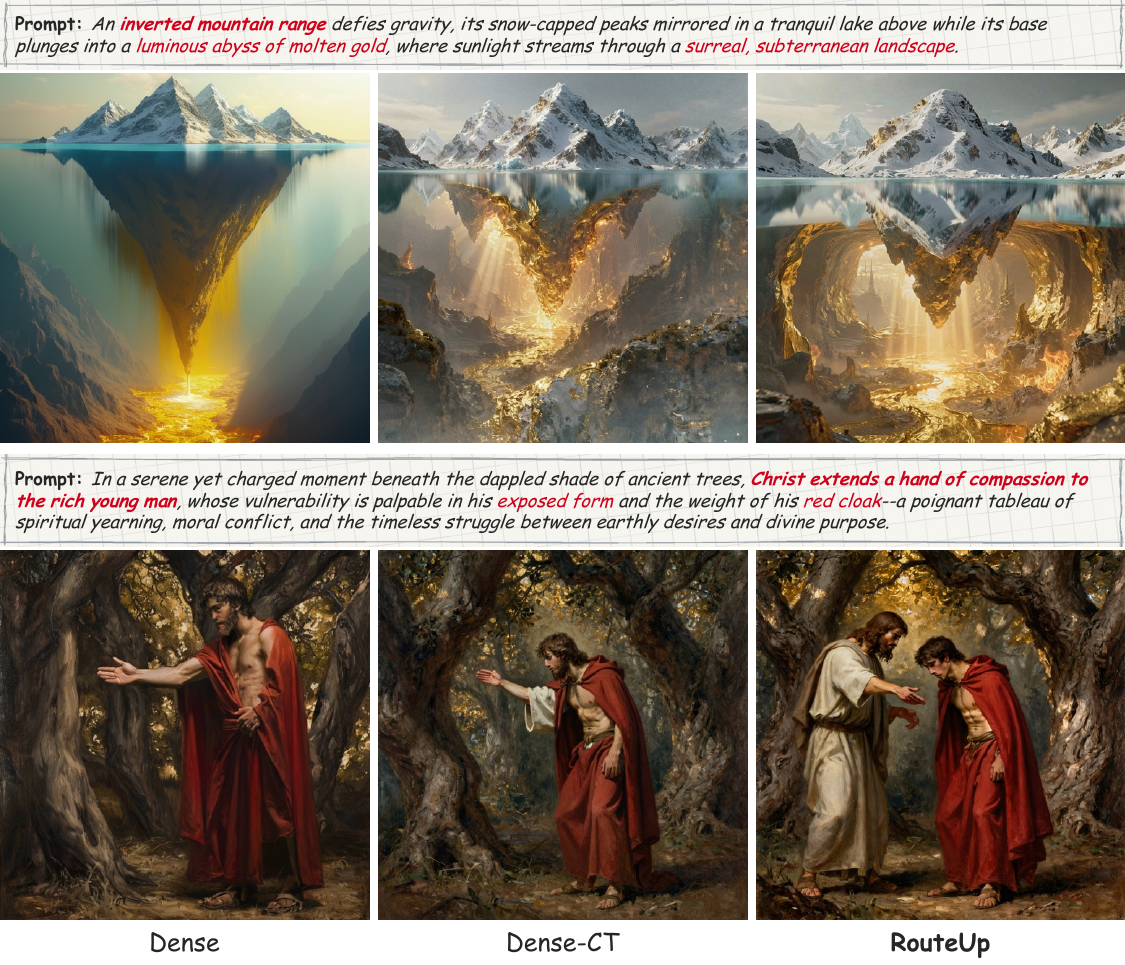}
   \caption{\textbf{Qualitative comparison on PRISM.}
Images are generated at $512\times512$ using i1-1B's original inference settings.
Key prompt phrases are highlighted in \textcolor{red}{red}.}
    \label{fig:visual_t2i}
    \vspace{-4mm}

\end{figure}

\subsection{Text-to-Image Generation}
\label{sec:t2i}

To test generalization beyond ImageNet, we apply RouteUp to text-to-image
generation with two architectures: PixArt-$\Sigma$~\cite{pixartsigma}
with cross-attention and i1-1B~\cite{i1} with dual-stream joint attention.
For i1-1B, we convert only the image-stream FFNs. Both
are fine-tuned at $512\times512$ on fine-t2i~\cite{ma2026fine} for 1K and
5K steps, respectively, with their native objectives and samplers, untying
G1 at 20\% of training as on ImageNet. We evaluate on
GenEval~\cite{ghosh2023geneval}, DPG-Bench~\cite{dpg}, and
PRISM~\cite{prism}. At matched activated FFN width, RouteUp consistently
outperforms Dense-CT on all three benchmarks for both models
(Tab.~\ref{tab:t2i}).
Qualitative comparisons (Fig.~\ref{fig:visual_t2i}) show better visual
quality and prompt adherence. More details are given in
Supp.~Sec.~\ref{sec:supp_t2i}.

\section{Conclusion}
\label{sec:conclusion}

In this work, we upcycle pretrained DiTs into MoEs that preserve
activated FFN width and match long-trained dense models with few
continued training steps. We propose RouteUp to address
\emph{routing exposure bias}. It uses grouped conversion to preserve the dense function at initialization, routing alignment to keep confident expert
choices consistent between reference and rollout states, and
staggered expert untying to sustain alignment gains during continued training.
Across dense SiT-S/B/L initializations for class-to-image generation
and two text-to-image architectures, PixArt-$\Sigma$ and i1-1B,
RouteUp achieves the best performance among the compared methods while preserving its dense counterpart’s activated FFN width. Our results highlight discrete
routing consistency between training and sampling in diffusion MoEs
and may inform routing design in larger sparse generative models.

\section*{LLM Usage Statement}

We used OpenAI ChatGPT and Codex to assist with language polishing, LaTeX formatting, code review, and debugging. The authors reviewed and verified all AI-assisted contributions to the article and take full responsibility for the scientific content, experimental results, and conclusions presented in this work.

{
    \small
    \bibliographystyle{ieeenat_fullname}
    \bibliography{main}
}

% =====================================================================
% RouteUp -- Supplementary Material, included after the shared bibliography.
% \tbd is defined in main.tex.
% =====================================================================
\clearpage
\maketitlesupplementary
\appendix
\setcounter{table}{0}
\setcounter{figure}{0}
\renewcommand{\thetable}{S\arabic{table}}
\renewcommand{\thefigure}{S\arabic{figure}}
% unique hyperref anchors for the restarted counters
\renewcommand{\theHtable}{S\arabic{table}}
\renewcommand{\theHfigure}{S\arabic{figure}}

% ============================ BEGIN BODY ============================

\section{Implementation Details}
\label{sec:supp_impl}

\subsection{Temporal Response Partitioning}
\label{app:partition}

\paragraph{Shared channels.}
Dense2MoE~\cite{zheng2025dense2moe} assigns important pretrained
FFN channels to an always-active shared expert.
Following this design, we retain a shared expert alongside
the routed groups.
Inspired by ExpertWeaver's activation-based construction of
shared experts~\cite{zhao2026expertweaver}, we select channels
with strong output contributions across diffusion time.

For each FFN layer, we divide the diffusion-time interval
$t\in[0,1]$ into $B$ bins and collect channel statistics
within each bin.
Let $u_{i,j}$ be the scalar post-activation value of channel
$j$ for image token $i$, and let $W_{2,:,j}$ be the corresponding
column of the output projection.
Their product is the individual channel's output contribution.
Let $\mathcal{T}_r$ contain the tokens collected in bin $r$,
with $N_r=|\mathcal{T}_r|$ denoting their number.
For SiT, we measure the mean contribution magnitude as:
\begin{equation}
a_{j,r}
=\frac{1}{N_r}\sum_{i\in\mathcal{T}_r}
\bigl\|W_{2,:,j}u_{i,j}\bigr\|_2.
\label{eq:channel_response}
\end{equation}
For channels with nonzero total response, we define:
\begin{equation}
\bar a_j=\frac{1}{B}\sum_{r=1}^{B}a_{j,r},
\qquad
p_{j,r}=\frac{a_{j,r}}{\sum_{r'=1}^{B}a_{j,r'}}.
\label{eq:temporal_profile}
\end{equation}
Here, $\bar a_j$ measures overall response strength, while
$p_{j,r}$ describes its distribution across time.
The projection norm scales the strength but cancels
in the normalized temporal profile. We weight response strength by normalized temporal entropy:
\begin{equation}
s_j=\bar a_j\,
\frac{-\sum_{r=1}^{B}p_{j,r}\log p_{j,r}}{\log B}.
\label{eq:shared_score}
\end{equation}
The entropy factor equals one for uniform responses and
decreases as responses concentrate in fewer bins.
This favors strong, broadly distributed contributions:
temporally concentrated responses are downweighted,
while weak responses remain low-scoring even if uniform.
We use $0\log0=0$ and assign zero scores to zero-response
channels.
The $d_s$ highest-scoring channels form $\mathcal{I}_s$,
whose pretrained weights initialize the shared expert.

\paragraph{Routed channels.}
eDiff-I~\cite{balaji2022ediff} demonstrates the benefit of
denoisers specialized for different noise intervals.
Motivated by this temporal heterogeneity, we organize the
remaining channels by their response-weighted temporal centroids:
\begin{equation}
\mu_j=\sum_{r=1}^{B}\bar t_r p_{j,r},
\label{eq:partition}
\end{equation}
where $\bar t_r$ is the midpoint of bin $r$.
We sort channels by increasing $\mu_j$ and divide them into
consecutive subsets of widths $d_1,\ldots,d_G$.
Each subset forms a slice replicated into its group's experts.

\begin{table}[t]
\centering
\captionsetup{width=\columnwidth,justification=justified,singlelinecheck=false}
\caption{\textbf{RouteUp architectures and hyperparameters.}
Upper block: model configurations after untying.
Lower blocks: training settings shared across scales.
Step counts refer to continuation after conversion. The total parameter count of RouteUp and RouteUp Arch. (Scratch) on SiT-L is
1163.5M, correcting the typographical error of
1163.0M in Table~\ref{tab:dense2moe_sbl} of the main paper.}
\label{tab:supp_hparams}
\footnotesize
\setlength{\tabcolsep}{3pt}
\renewcommand{\arraystretch}{1.08}

\begin{tabularx}{\columnwidth}{
@{}X*{3}{>{\centering\arraybackslash}p{0.18\columnwidth}}@{}
}
\toprule
 & S & B & L \\
\midrule
Transformer blocks
 & 12 & 12 & 24 \\
Attention heads
 & 6 & 12 & 16 \\
Hidden width
 & 384 & 768 & 1024 \\
Dense FFN width
 & 1536 & 3072 & 4096 \\
Shared expert width
 & 768 & 1536 & 2048 \\
Routed expert width
 & 384 & 768 & 1024 \\
Activated params.\ (M)
 & 33.0 & 130.7 & 458.5 \\
Total params.\ (M)
 & 82.6 & 329.0 & 1163.5 \\
\midrule
Converted FFNs
 & \multicolumn{3}{c}{All Transformer blocks} \\
Activation
 & \multicolumn{3}{c}{GELU} \\
Routed groups $\times$ experts
 & \multicolumn{3}{c}{$2\times8$} \\
Dense initialization
 & \multicolumn{3}{c}{500K steps, EMA weights} \\
Optimizer
 & \multicolumn{3}{c}{AdamW} \\
Learning rate
 & \multicolumn{3}{c}{$10^{-4}$} \\
Weight decay
 & \multicolumn{3}{c}{0} \\
Global batch size
 & \multicolumn{3}{c}{256} \\
Continuation steps
 & \multicolumn{3}{c}{50K} \\
Grad.\ clip / precision
 & \multicolumn{3}{c}{1.0 / bf16} \\
EMA decay
 & \multicolumn{3}{c}{0.9999} \\
Flow-matching loss weight
 & \multicolumn{3}{c}{1} \\
Load-balancing weight $\lambda_{\mathrm{bal}}$
 & \multicolumn{3}{c}{0.01} \\
Router warm-up
 & \multicolumn{3}{c}{1K steps} \\
\midrule
Alignment weight $\lambda_{\mathrm{A}}$
 & \multicolumn{3}{c}{0.05 after ramp-up} \\
Alignment schedule
 & \multicolumn{3}{c}{1K--5K, cosine ramp} \\
Alignment interval $r$
 & \multicolumn{3}{c}{4 optimization steps} \\
Rollout horizons $\mathcal{K}$
 & \multicolumn{3}{c}{$\{1,2,4,8\}$, cycled} \\
Rollout solver
 & \multicolumn{3}{c}{dopri5, EMA model} \\
Solver tolerances
 & \multicolumn{3}{c}{atol $10^{-6}$, rtol $10^{-3}$} \\
Confidence mask
 & \multicolumn{3}{c}{$\Delta\geq\operatorname{med}(\Delta)$} \\
Time weight $w(t)$
 & \multicolumn{3}{c}{$0.25+0.75\,t^2$} \\
Untying step $U_s$
  & \multicolumn{3}{c}{10K} \\
\bottomrule
\end{tabularx}
\end{table}

\begin{table*}[t]
\centering
\caption{\textbf{Upcycling architectures and routing configurations.}
Expert counts and intermediate widths refer to one converted FFN.
For RouteUp, $2\times8$ denotes two routed groups with eight experts each.}
\label{tab:supp_upcycling_configs}
\footnotesize
\setlength{\tabcolsep}{4pt}
\renewcommand{\arraystretch}{1.12}

\begin{tabularx}{\textwidth}{
l*{4}{>{\centering\arraybackslash}X}c
}
\toprule
Method
& Converted blocks
& Shared expert
& Routed experts
& Routed expert width
& Routing \\
\midrule
Sparse Upcycling
& Last half
& None
& 8
& $4d$
& EC, $c=1$ \\

Drop-Upcycling
& All
& None
& 8
& $4d$
& TC, global top-2 \\

Virtual Group
& All
& None
& 16
& $2d$
& TC, global top-2 \\
\midrule
\rowcolor[gray]{0.93}
\textbf{RouteUp}
& All
& $1\times2d$
& $2\times8$
& $d$
& TC, top-1 per group \\
\bottomrule
\end{tabularx}
\end{table*}

\paragraph{Implementation.}
We apply this partitioning procedure to all evaluated models,
using their dense checkpoints before conversion.
For the ImageNet experiments, we use $B=16$ and estimate
responses with the EMA weights of the 500K-step dense
checkpoint on 100K distinct training images in total.
After shuffling, we assign 6,250 images to each bin.
For each image, we sample one diffusion time uniformly
within its assigned bin and one Gaussian noise realization,
with $t=0$ denoting pure noise.
All 256 image tokens contribute to the statistics of
that bin in every FFN layer.

In the default configuration, we select the top 50\% of
intermediate channels in each FFN by the shared score $s_j$
in Eq.~\eqref{eq:shared_score} to form the shared expert.
We sort the remaining channels by increasing temporal
centroid and split the ordered list into two equal-sized
halves: the lower-centroid half forms the noise-side
group G1, and the higher-centroid half forms the data-side
group G2.
Each group contains one quarter of the original FFN's
intermediate channels.
These labels describe their initial temporal response
preferences; both groups use token-level routing and
remain active at all diffusion times.

\subsection{Router and Unit Gate}
\label{sec:supp_gate}

In each MoE layer, each group uses a bias-free linear
router applied to the FFN input, producing logits
$z\in\mathbb{R}^{M}$.
For the default grouped initialization, router weights
are sampled independently from
$\mathcal{N}(0,\sigma_{\mathrm{R}}^2)$,
where $\sigma_{\mathrm{R}}=10^{-3}\sqrt{384/d}$
and $d$ is the router input width.
Each token selects $e=\arg\max_m z_m$ in each group,
and the selected expert uses the gate:
\begin{equation}
 g_e = 1 + s\,\frac{p_e-\operatorname{sg}(p_e)}{\operatorname{sg}(p_e)},
 \qquad p=\operatorname{softmax}(z),
 \label{eq:supp_gate}
\end{equation}
where $\operatorname{sg}(\cdot)$ denotes stop-gradient. Its forward value is
exactly 1, so the converted model reproduces the dense output at
initialization, and its gradient is $s\,\nabla\log p_e$, through which the
flow-matching loss trains the router. During the first 1K steps, $s$
increases linearly from 0 to 1 and the logits are scaled by a factor
increasing linearly from 0.1 to 1; both are 1 afterwards.

\subsection{Hyperparameters}
\label{sec:supp_hparams}

Tab.~\ref{tab:supp_hparams} summarizes the architectures and
training settings of RouteUp on SiT-S/B/L.
All step counts refer to continuation after conversion.

We use the 1K router warm-up described in
Sec.~\ref{sec:supp_gate}, gradually introducing main-task
gradients to G2's router.
The alignment weight is zero during warm-up, increases
to 0.05 through a cosine ramp over steps 1K--5K,
and remains constant afterwards.

G1's experts remain tied and its router frozen until
$U_s=10$K for SiT-S/B/L.
At release, the trained tied parameters, optimizer states,
and EMA values are copied to the independent experts.
G1 then begins independent specialization with the
full alignment weight, without an additional ramp-up.

For ImageNet training, rollout endpoints are selected
from 250 uniformly spaced points,
$\tau_j=j/249$ for $j=0,\ldots,249$.
A horizon $K$ spans $K$ grid intervals.
We integrate the EMA model between the selected endpoints
using adaptive dopri5, with absolute and relative
tolerances of $10^{-6}$ and $10^{-3}$, respectively.
The solver chooses its internal integration steps
adaptively within this interval.

% Add to the preamble if not already loaded:
% \usepackage{booktabs,array,tabularx}

% ---------------------------------------------------------

\subsection{Upcycling Baselines}
\label{sec:supp_baselines}

Table~\ref{tab:supp_upcycling_configs} summarizes our SiT
implementations of the three upcycling baselines alongside RouteUp.
All methods retain GELU.
Here, $d$ denotes the backbone hidden width: 384, 768, and
1024 for SiT-S, B, and L, respectively.
Activated and total parameter counts are reported in Table~\ref{tab:dense2moe_sbl} of the main paper.

\paragraph{Sparse Upcycling~\cite{sparseupcycling}.}
Converted FFNs are copied into full-width experts.
EC routing operates independently per image:
with capacity factor $c=1$, each expert selects 32 of the
256 tokens, giving one assignment per token on average.
Selected gate weights are normalized to sum to one for
each covered token.
Uncovered tokens receive zero FFN contribution and
retain the residual connection.

\paragraph{Drop-Upcycling~\cite{dropupcycling}.}
We use dropless TC top-2 routing, with selected gate
weights normalized to sum to one.
Each expert copies the dense FFN and independently
selects 50\% of its intermediate channels at random
for reinitialization.
The same channel mask selects rows and biases of the
first projection and columns of the second projection.
For each selected tensor, Gaussian initialization matches
the mean and standard deviation of its selected pretrained
entries.
Output biases and non-FFN parameters are retained.
This partial reinitialization changes the function at conversion.

\begin{algorithm}[t]
\small
\caption{RouteUp training on SiT.
$u$ counts completed updates;
$x_\tau^{\mathrm{ref}}=(1-\tau)x_0+\tau x_1$.
Schedules and masks follow
Secs.~\ref{sec:supp_hparams} and~\ref{sec:supp_objective}.}
\label{alg:routeup}
\begin{algorithmic}[1]
\Require Dense checkpoint; updates $U$; release step $U_s$;
alignment start $U_A$; interval $r$; horizons $\mathcal{K}$;
time grid $\{\tau_j\}_{j=0}^{N-1}$

\State Initialize $\theta$ by grouped conversion;
tie G1 and detach Router~1's logits
\State Initialize AdamW; $\bar\theta\gets\theta$

\For{$u=0,\ldots,U-1$}
  \If{$u=U_s$}
    \State Untie G1 by copying parameters, Adam states,
    and EMA values; enable Router~1 gradients
  \EndIf
  \State Sample $(x_1,c)$ and $x_0\sim\mathcal{N}(0,I)$
  \State $\mathsf{active}\gets
  (u\ge U_A)\land((u-U_A)\bmod r=0)$
  \If{$\mathsf{active}$}
    \State Cycle $K\in\mathcal{K}$;
    select $j\in\{K,\ldots,N-1\}$
    \State $(t_{\mathrm{start}},t)\gets(\tau_{j-K},\tau_j)$
  \Else
    \State Sample $t$ from the FM time distribution
  \EndIf

  \State Compute reference logits,
  $\mathcal{L}_{\mathrm{FM}}$, and $\mathcal{L}_{\mathrm{bal}}(u)$
  from $f_\theta(x_t^{\mathrm{ref}},t,c)$
  \State $\mathcal{L}_{\mathrm{A}}(u)\gets0$

  \If{$\mathsf{active}$}
    \State Generate $x_t^{\mathrm{roll}}$ by EMA dopri5
    rollout from $x_{t_{\mathrm{start}}}^{\mathrm{ref}}$
    to $t$, without gradients
    \State Extract router inputs using
    $f_\theta(x_t^{\mathrm{roll}},t,c)$ without gradients
    \State Recompute online router logits on
    detached inputs with gradients enabled
    \State Compute $\mathcal{L}_{\mathrm{A}}(u)$
    with detached reference targets and group masks
  \EndIf

  \State Update $\theta$ using Eq.~\eqref{eq:supp_total}
  and gradient clipping
  \State $\bar\theta\gets\operatorname{EMA}(\bar\theta,\theta)$
\EndFor
\State \Return $\bar\theta$
\end{algorithmic}
\end{algorithm}

\paragraph{Virtual Group~\cite{he2024upcycling}.}
Each dense FFN is split into two contiguous shards,
whose replicas are arranged in pairs containing one copy
of each shard.
Paired router rows are initialized identically, with stable
tie-breaking ensuring that the initial top-2 selection covers
both shards.
These router rows train independently.
The groups are virtual: replicas retain their shard identities,
but the global top-2 router does not enforce one selection
from each group.
A token may therefore select two replicas of one shard
and none of the other.
In RouteUp, each group has an independent top-1 router,
ensuring that every token selects exactly one expert
from each group throughout training.
The Virtual Group router applies softmax over all experts
and retains the selected probabilities without renormalization.
In our GELU implementation of this baseline, both projection
weights and the first-projection bias are scaled by four,
while the original output bias is copied unchanged into
each expert.
This initialization ensures initial shard coverage but does
not guarantee exact preservation of the dense function.

\paragraph{Training.}
At each scale, all three baselines continue from the same
500K-step dense checkpoint for 50K steps, using the optimizer,
batch size, precision, and EMA settings in
Tab.~\ref{tab:supp_hparams}.
Sparse Upcycling uses no load-balancing loss.
Drop-Upcycling uses global load balancing with weight 0.02,
while Virtual Group uses layer-averaged Switch load
balancing with weight 0.01.

\begin{figure*}[!t]
\centering
\includegraphics[width=\linewidth]{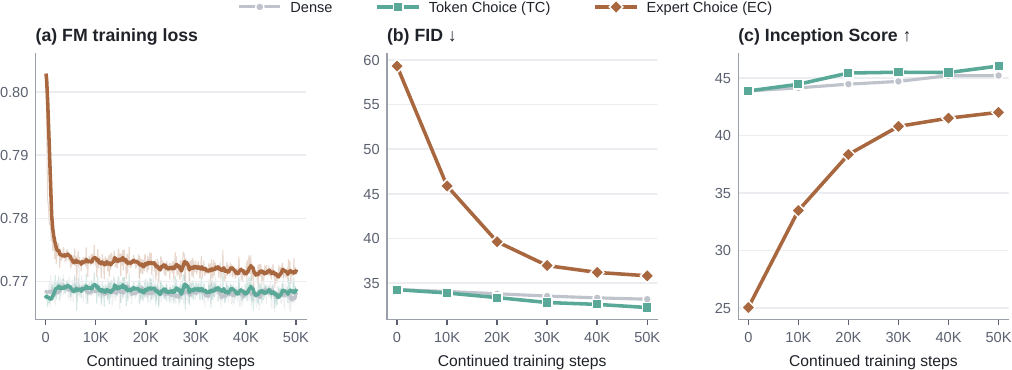}
\caption{\textbf{Token Choice vs.\ Expert Choice.}
Both are converted from the same 500K-step Dense SiT-B
checkpoint and trained for 50K steps.}
\label{fig:supp_tcec}
\end{figure*}

\subsection{Exposure-Bias Baselines}
\label{sec:supp_eb_baselines}

We apply IP~\cite{rollout1}, CDM~\cite{daras2023consistent},
and ES~\cite{rollout2} separately to grouped conversion
on SiT-B.
We adapt their input-perturbation, martingale-regularization,
and epsilon-scaling mechanisms to linear flow matching,
as detailed below.
IP and CDM use the grouped-conversion continuation recipe,
without routing alignment or untying.
ES is applied only at sampling time.

\paragraph{Input perturbation (IP).}
We adapt IP by perturbing the training input:
\begin{equation}
  \tilde{x}_t=x_t+\gamma(1-t)\eta,
  \qquad \eta\sim\mathcal{N}(0,I),
  \label{eq:supp_ip}
\end{equation}
where $\gamma=0.1$.
The regression target remains $x_1-x_0$, and independent
perturbations are sampled at every update.

\paragraph{Consistency regularization (CDM).}
We adapt CDM through the coordinates
$y=x_t/t$ and $\sigma=(1-t)/t$, with denoised prediction
$D_\theta(y,\sigma)=x_t+(1-t)f_\theta(x_t,t,c)$.
For $t\geq10^{-4}$ and $\sigma>0.002$, we generate two
independent reverse VE-SDE paths from the same starting
state using five Euler--Maruyama steps on a power-law
noise grid with exponent $\rho=7$.
Both paths end at noise level $\max(\sigma-\delta,0.002)$,
where $\delta\sim\mathcal{U}(0,0.05)$.
Let $D_0$ denote the starting prediction and $D_1,D_2$
the endpoint predictions. The regularizer is:
\begin{equation}
  \mathcal{L}_{\mathrm{CDM}}
  =\frac{1}{n}\mathbb{E}
  \left[\left\langle D_1-D_0,D_2-D_0\right\rangle\right],
  \label{eq:supp_cdm}
\end{equation}
where $n$ is the number of latent coordinates.
Path generation is detached, while gradients pass through
all three predictions.
We add $2\mathcal{L}_{\mathrm{CDM}}$ at every update;
states outside the specified range contribute zero
to this term.

\paragraph{Epsilon scaling (ES).}
We adapt ES by converting the CFG-combined velocity $v$
into a noise prediction, scaling it, and converting back:
\begin{equation}
  \hat{\epsilon}=x_t-tv,
  \qquad
  v_{\mathrm{ES}}=\frac{x_t-\hat{\epsilon}/b}{t}.
  \label{eq:supp_es}
\end{equation}
The correction applies for $t>0$; the velocity at $t=0$
is unchanged.
We evaluate $b\in\{0.995,0.999,1,1.001,1.005\}$ on
5K calibration samples per CFG setting, allowing both
attenuation and amplification of the noise prediction.
We treat $b=1$ as the unscaled control.
Selecting the non-unit coefficient with the lowest
calibration FID gives $b=0.999$ for both CFG settings,
corresponding to a slight amplification.

\begin{table*}[!t]
\centering
\begin{threeparttable}
\captionsetup{
  width=\textwidth,
  justification=justified,
  singlelinecheck=false
}
\caption{\textbf{Generation quality and cost across SiT scales.}
ImageNet $256\times256$, EMA, Euler-250, CFG$=1.0$,
and 50,000 samples.
Train: hours on four GPUs.
Infer.: seconds per 128 images, including VAE decoding,
on one GPU.
FLOPs are per image per forward pass, excluding VAE decoding.
Best FID and IS within each scale are bold.}
\label{tab:supp_cost}
\footnotesize
\setlength{\tabcolsep}{3pt}
\renewcommand{\arraystretch}{1.16}
\begin{tabularx}{\textwidth}
{@{}llc*{7}{>{\centering\arraybackslash}X}@{}}
\toprule
& Method & Training Steps
& Active (M) & Total (M) & FLOPs (G)
& Train (h) & Infer. (s)
& FID $\downarrow$ & IS $\uparrow$ \\
\midrule
& Dense
& 500K
& 33.0 & 33.0 & 12.11 & 24.83 & 5.79
& 56.20 & 25.52 \\
& Dense-CT
& \textcolor{gray}{500K}+50K
& 33.0 & 33.0 & 12.11 & 2.40 & 5.79
& 55.01 & 26.07 \\
& RouteUp Arch. (Scratch)
& 550K
& 33.0 & 82.6 & 12.15 & 45.82 & 6.48
& 53.17 & 27.29 \\
\rowcolor[gray]{0.93}
\cellcolor{white}
\multirow{-4}{*}{\rotatebox[origin=c]{90}{\textbf{SiT-S}}}
& \textbf{RouteUp (Ours)}
& \textcolor{gray}{500K}+50K
& 33.0 & 82.6 & 12.15 & 5.87 & 6.50
& \textbf{49.98} & \textbf{28.54} \\
\midrule
& Dense
& 500K
& 130.5 & 130.5 & 46.01 & 30.65 & 12.26
& 34.28 & 43.89 \\
& Dense-CT
& \textcolor{gray}{500K}+50K
& 130.5 & 130.5 & 46.01 & 3.06 & 12.26
& 33.21 & 45.23 \\
& RouteUp Arch. (Scratch)
& 550K
& 130.7 & 329.0 & 46.09 & 49.68 & 13.03
& 33.85 & 44.23 \\
\rowcolor[gray]{0.93}
\cellcolor{white}
\multirow{-4}{*}{\rotatebox[origin=c]{90}{\textbf{SiT-B}}}
& \textbf{RouteUp (Ours)}
& \textcolor{gray}{500K}+50K
& 130.7 & 329.0 & 46.09 & 6.62 & 13.00
& \textbf{28.21} & \textbf{51.57} \\
\midrule
& Dense
& 500K
& 458.1 & 458.1 & 161.40 & 52.45 & 34.33
& 18.76 & 71.77 \\
& Dense-CT
& \textcolor{gray}{500K}+50K
& 458.1 & 458.1 & 161.40 & 5.57 & 34.33
& 18.38 & 73.12 \\
& RouteUp Arch. (Scratch)
& 550K
& 458.5 & 1163.5 & 161.60 & 86.36 & 36.84
& 19.13 & 69.89 \\
\rowcolor[gray]{0.93}
\cellcolor{white}
\multirow{-4}{*}{\rotatebox[origin=c]{90}{\textbf{SiT-L}}}
& \textbf{RouteUp (Ours)}
& \textcolor{gray}{500K}+50K
& 458.5 & 1163.5 & 161.60 & 12.83 & 36.85
& \textbf{16.99} & \textbf{78.77} \\
\bottomrule
\end{tabularx}
\end{threeparttable}
\end{table*}

\subsection{Routing Rules for Function-Preserving Conversion}
\label{sec:supp_tcec}

We compare Token Choice (TC) and Expert Choice (EC) under
grouped conversion alone.
Our TC conversion selects exactly one expert per group.
Together with identical replicas within each group and unit
forward gates, this preserves the dense function at initialization.
EC balances expert load but does not guarantee that every token
is covered by every group.
With a capacity factor of one, 35.68\% of token--group pairs
are uncovered at initialization, omitting the corresponding
FFN contributions despite inheriting the dense weights.
The initial FID is 59.30, compared with 34.28 for the dense model.

As shown in Fig.~\ref{fig:supp_tcec}, EC's flow-matching loss
jumps to about 0.80 and stays above both dense and TC training.
After 50K steps, EC reaches 35.83 FID and 42.03 IS,
with FID still worse than the dense starting point.
TC matches the dense loss at initialization and reaches
32.28 FID and 46.06 IS after the same continuation budget.
These results support group-wise TC for function-preserving
upcycling in this setting.

\subsection{Training Objective}
\label{sec:supp_objective}

At continuation step $u$, RouteUp minimizes:
\begin{equation}
 \mathcal{L}(u)
 =\mathcal{L}_{\mathrm{FM}}
 +\lambda_{\mathrm{bal}}\mathcal{L}_{\mathrm{bal}}(u)
 +\lambda_{\mathrm{A}}(u)\mathcal{L}_{\mathrm{A}}(u),
 \label{eq:supp_total}
\end{equation}
where $\lambda_{\mathrm{bal}}=0.01$.
The alignment weight $\lambda_{\mathrm{A}}(u)$ is zero
during the first 1K steps, increases to 0.05 through a
cosine ramp over steps 1K--5K, and remains constant thereafter.
We define router-training masks
$m_1(u)=\mathbf{1}[u\ge U_s]$ and $m_2(u)=1$.
The unit gate in Eq.~\eqref{eq:supp_gate} uses gradient
strength $s\,m_g(u)$, where $s$ increases linearly from
0 to 1 during the first 1K continuation steps and remains
1 thereafter. Its forward value remains 1.

For load balancing, we use a fixed loss weight
$\lambda_{\mathrm{bal}}=0.01$ throughout training.
For each MoE layer, the load-balancing term is:
\begin{equation}
 \mathcal{L}_{\mathrm{bal}}(u)
 =\frac{1}{G}\sum_{g=1}^{G}m_g(u)\,
 M\sum_{e=1}^{M}\bar P_{g,e}\,f_{g,e},
 \label{eq:supp_bal}
\end{equation}
where $\bar P_{g,e}$ is the mean router probability
over batch tokens, and $f_{g,e}$ is the fraction
dispatched to expert $e$, treated as a constant.
We average this term over MoE layers.
The divisor remains $G$ throughout training, so G2's
load-balancing coefficient is unchanged at $U_s$.
Routing alignment follows Eq.~\eqref{eq:alignment} in the main paper:
before $U_s$, G1's terms are excluded from the numerator,
while the denominator still counts confident positions
in both groups.
Alg.~\ref{alg:routeup} summarizes the training procedure.

\subsection{Training and Inference Cost}
\label{sec:supp_cost}

Table~\ref{tab:supp_cost} reports quality and cost across
SiT-S/B/L. Starting from a pretrained dense checkpoint,
RouteUp achieves lower FID and higher IS after 50K
continuation steps than the same MoE architecture
trained from scratch for 550K steps at all three scales.
On SiT-B, RouteUp reaches 28.21 FID versus 33.85 for
RouteUp Arch.\ (Scratch), requiring 6.62 hours of
additional training. Including dense pretraining,
the training time totals 37.27 hours, compared with
49.68 hours for the Scratch baseline.
Relative to Dense-CT, RouteUp spends more time on
the same 50K updates (6.62 versus 3.06 hours)
but improves FID from 33.21 to 28.21. MoE training splits dense FFN computation into smaller
expert GEMMs and adds token dispatch and aggregation,
incurring overhead in both forward and backward passes.
RouteUp further adds periodic EMA rollouts and
routing alignment.

Training uses four NVIDIA H200 GPUs with global
batch 256. The table reports 500K-step training for
Dense, 550K-step training for RouteUp Arch.\ (Scratch),
and 50K-step continuation for Dense-CT and RouteUp.
The gray 500K denotes reused pretraining, whose cost
is excluded from the continuation rows.
Training time includes data loading, optimizer and EMA updates,
and rollout alignment where applicable, but excludes evaluation
and inter-stage gaps.

\begin{table*}[t]
\centering
\begin{threeparttable}
\captionsetup{
  width=\textwidth,
  justification=justified,
  singlelinecheck=false
}
\caption{\textbf{Quality and cost of dense and MoE baselines on SiT-B/2.}
ImageNet $256\times256$, EMA, Euler-250, CFG$=1.0$,
and 50,000 samples.
Train: hours on four GPUs.
Infer.: seconds per 128 images, including VAE decoding,
on one GPU.
FLOPs are per image per forward pass, excluding VAE decoding.
Best FID and IS are bold.}
\label{tab:supp_moe_comparison}
\footnotesize
\setlength{\tabcolsep}{3pt}
\renewcommand{\arraystretch}{1.16}
\begin{tabularx}{\textwidth}
{@{}lc*{7}{>{\centering\arraybackslash}X}@{}}
\toprule
Method & Training Steps
& Active (M) & Total (M) & FLOPs (G)
& Train (h) & Infer. (s)
& FID $\downarrow$ & IS $\uparrow$ \\
\midrule
Dense
& 500K
& 130.5 & 130.5 & 46.01 & 30.65 & 12.26
& 34.28 & 43.89 \\
Dense-CT
& \textcolor{gray}{500K}+50K
& 130.5 & 130.5 & 46.01 & 3.06 & 12.26
& 33.21 & 45.23 \\
\midrule
RouteUp Arch. (Scratch)
& 550K
& 130.7 & 329.0 & 46.09 & 49.68 & 13.03
& 33.85 & 44.23 \\
TC-DiT
& 550K
& 130.5 & 328.9 & 46.03 & 33.17 & 12.59
& 34.84 & 44.02 \\
EC-DiT
& 550K
& 130.5 & 328.9 & 46.03 & 33.20 & 12.55
& 30.64 & 49.14 \\
DiffMoE
& 550K
& 134.1 & 332.5 & 47.90 & 33.83 & 13.71
& 29.24 & 51.21 \\
\midrule
\rowcolor[gray]{0.93}
\textbf{RouteUp (Ours)}
& \textcolor{gray}{500K}+50K
& 130.7 & 329.0 & 46.09 & 6.62 & 13.00
& \textbf{28.21} & \textbf{51.57} \\
\bottomrule
\end{tabularx}
\end{threeparttable}
\end{table*}

Inference is measured on one H200 with batch 128,
EMA weights, Euler-250, and CFG$=1.0$.
We report the median of three runs after warm-up,
including sampling and VAE decoding but excluding
model loading and image-file output.
MoE inference uses optimized token dispatch, grouped
GEMM, and output aggregation without changing the
routing or gate rules.
Dense-CT reuses the Dense timing; Scratch models
are timed separately.
RouteUp and RouteUp Arch.\ (Scratch) have similar
measured inference times on SiT-S and SiT-B,
so the quality gains require no additional inference
modules over the same architecture.
Compared with Dense, RouteUp adds 12.3\%, 6.0\%,
and 7.3\% inference time on SiT-S/B/L, respectively.
Alignment and untying are used only during training.

At matched activated FFN widths, RouteUp adds less
than 0.4\% FLOPs across scales.
The inference overhead comes from token dispatch,
output aggregation, and smaller expert matrix operations.

\section{More Experiments}
\label{sec:supp_abl}

\subsection{Comparison with Dense and MoE Baselines}
\label{sec:supp_scratch_moe}

Table~\ref{tab:supp_cost} shows that RouteUp outperforms
Dense-CT and the same grouped architecture trained from
scratch across SiT-S/B/L at CFG$=1.0$.
The Scratch architecture uses neither routing alignment
nor untying.

Table~\ref{tab:supp_moe_comparison} further compares RouteUp
with representative MoE baselines trained from scratch
on SiT-B/2.
TC-DiT~\cite{dit-moe} and EC-DiT~\cite{ecdit} follow the MoE configurations of their
original work.
For a fairer comparison in total parameter budget,
we configure DiffMoE~\cite{diffmoe} with eight experts per MoE block,
giving 332.5M total parameters compared with RouteUp's
329.0M.
The scratch baselines train for 550K steps, while RouteUp
continues a 500K-step dense checkpoint for 50K steps.

At CFG$=1.0$, EC-DiT outperforms TC-DiT when trained
from scratch.
For grouped upcycling, however, EC does not guarantee
that every token is covered by every channel group
and therefore does not guarantee preservation of the
dense function at conversion (Sec.~\ref{sec:supp_tcec}).
RouteUp therefore uses top-1 TC routing within each group.
RouteUp and DiffMoE rank first and second on both metrics,
with RouteUp reaching 28.21 FID and 51.57 IS,
compared with 29.24 and 51.21 for DiffMoE.

Starting from the same 500K-step dense checkpoint,
RouteUp and Dense-CT require 6.62 and 3.06 hours,
respectively, for an additional 50K updates on four GPUs.
These times exclude the reused dense pretraining.
The 550K-step training times from scratch
for TC-DiT, EC-DiT, and DiffMoE range from 33.17
to 33.83 hours.

At CFG$=1.0$, RouteUp requires 46.09 G FLOPs per image
per forward pass, close to TC-DiT and EC-DiT (46.03 G)
and below DiffMoE (47.90 G).
Using consistent inference optimization and timing protocols
(Sec.~\ref{sec:supp_cost}), RouteUp takes 13.00 seconds
per 128 images, compared with 13.71 seconds for DiffMoE.
TC-DiT and EC-DiT are slightly faster at 12.59 and
12.55 seconds, respectively.

\subsection{Untying and Alignment Controls}
\label{sec:supp_controls}

Table~\ref{tab:supp_controls} examines whether changes to
alignment or router timing can replace expert parameter
tying, and whether the choice of tied groups matters.
Although RouteUp trails alignment alone at 30K, it
continues improving and achieves the best FID and IS
at 50K.
Untying without alignment remains worse, while tying
G2 or both groups also underperforms the default strategy
of tying G1.
These results support combining routing alignment with
selective expert tying.

\begin{table*}[t]
\centering
\begin{threeparttable}
\caption{\textbf{Training dynamics of SiT-B ablations at CFG$=1.0$.}
FID and IS at 30K, 40K, and 50K continuation steps.
All evaluations use EMA weights, Euler-250, and 50,000 generated images.
Best values in each column are in bold.}
\label{tab:supp_controls}

\footnotesize
\setlength{\tabcolsep}{12pt}
\renewcommand{\arraystretch}{1.12}

\begin{tabular}{lrrrrrr}
\toprule
\multirow{2}{*}{Method}
& \multicolumn{2}{c}{30K}
& \multicolumn{2}{c}{40K}
& \multicolumn{2}{c}{50K} \\
\cmidrule(lr){2-3}
\cmidrule(lr){4-5}
\cmidrule(lr){6-7}
& FID $\downarrow$ & IS $\uparrow$
& FID $\downarrow$ & IS $\uparrow$
& FID $\downarrow$ & IS $\uparrow$ \\
\midrule

\multicolumn{7}{l}{\emph{Untying variants}} \\
\addlinespace[2pt]

Routing align.\ w/o untying
& \textbf{29.26} & \textbf{51.17}
& 30.43 & 50.35
& 31.67 & 47.98 \\

Untying w/o routing align.
& 32.86 & 45.51
& 32.75 & 45.56
& 32.35 & 46.00 \\

Delay G1 routing align.
& 29.73 & 50.01
& 29.93 & \textbf{51.31}
& 30.90 & 49.74 \\

Delay Router~1
& 29.42 & 49.74
& 29.71 & 50.12
& 31.04 & 49.04 \\

Share G2 instead of G1
& 30.58 & 49.61
& 33.70 & 46.96
& 34.07 & 46.00 \\

Share both until 10K
& 30.58 & 48.39
& 29.29 & 50.89
& 29.57 & 50.58 \\

\midrule
\multicolumn{7}{l}{\emph{Alignment and rollout controls}} \\
\addlinespace[2pt]

W/o untying, align.\ off at 30K
& \textbf{29.26} & \textbf{51.17}
& 30.26 & 48.73
& 32.04 & 46.10 \\

Matched noise
& 29.71 & 49.51
& 29.91 & 50.33
& 31.36 & 48.45 \\

\midrule
\rowcolor[gray]{0.90}
\textbf{RouteUp}
& 30.92 & 47.80
& \textbf{28.63} & 50.82
& \textbf{28.21} & \textbf{51.57} \\
\bottomrule
\end{tabular}
\end{threeparttable}
\end{table*}

\paragraph{Timing controls.}
Both delay controls keep G1's experts independent from
initialization.
Delaying G1 alignment until 10K retains its router's
main-task and load-balancing updates; delaying Router~1
freezes all its updates until 10K. G2 is unchanged.
Separately, we resume alignment without untying from its
30K checkpoint and disable alignment thereafter,
retaining FM and load balancing.
This branch shares its 30K metrics with the parent.
All three controls exhibit worsening FID after 30K
and finish behind RouteUp.
Thus, delaying alignment or router updates, or stopping
alignment at 30K, does not reproduce RouteUp's late-stage
improvement.

\subsection{Perturbation Source for Routing Alignment}
\label{sec:supp_matched_noise}

We test whether routing alignment benefits merely from
robustness to random input perturbations.
Unlike IP, which perturbs the input to the flow-matching
objective (Sec.~\ref{sec:supp_eb_baselines}), this control
changes only the perturbed state used for routing alignment.
The flow-matching input, alignment objective, and
expert-untying schedule remain unchanged.
Specifically, we replace the rollout state with the
reference state plus a Gaussian random direction,
rescaled to match the spatial $L_2$ norm of the true
rollout residual for each sample and latent channel.
This preserves perturbation magnitude while randomizing
its direction and spatial structure.

As shown in Table~\ref{tab:supp_controls}, matched noise
outperforms RouteUp at 30K but reaches 31.36 FID and
48.45 IS at 50K, compared with 28.21 and 51.57 for RouteUp.
Thus, under the same training recipe, alignment with
magnitude-matched random perturbations does not recover
the final benefit of model-generated rollout states.

\subsection{Alignment Objective Controls}
\label{sec:supp_branches}

We examine three design choices in routing alignment:
whether supervising switched positions improves upon
reinforcing unchanged routes alone, whether confidence-based
target selection is beneficial, and whether the default
time weighting improves upon uniform weighting.
Each variant changes only the specified component;
all other RouteUp settings, including 10K untying,
remain unchanged.

As shown in Tab.~\ref{tab:supp_branch}, removing switch
terms from the numerator while retaining the original
denominator and loss coefficient worsens both FID and IS.
This supports including switch supervision alongside
agreement supervision under the default training recipe.
Removing confidence selection also degrades performance,
supporting the use of confident reference routes as targets.
Finally, replacing $w(t)=0.25+0.75t^2$ with $w(t)=1$
yields worse results.
Since the alignment coefficient is unchanged, this
comparison evaluates the weighting scheme as a whole,
including changes in both temporal allocation and overall
supervision strength.

\begin{table}[t]
\centering
\captionsetup{width=\columnwidth,justification=justified,singlelinecheck=false}
\begin{threeparttable}
\caption{\textbf{Alignment objective controls on SiT-B.}
50K continuation steps, EMA, Euler-250, CFG$=1.0$,
and 50,000 samples.}
\label{tab:supp_branch}
\footnotesize
\setlength{\tabcolsep}{4pt}
\renewcommand{\arraystretch}{1.12}
\begin{tabularx}{\columnwidth}
{@{}l*{2}{>{\centering\arraybackslash}X}@{}}
\toprule
Setting & FID $\downarrow$ & IS $\uparrow$ \\
\midrule
Agree only (w/o switch) & 30.68 & 48.78 \\
W/o confidence selection & 31.12 & 48.18 \\
Constant $w(t)=1$ & 34.00 & 44.03 \\
\midrule
\rowcolor[gray]{0.93}
\textbf{RouteUp} & \textbf{28.21} & \textbf{51.57} \\
\bottomrule
\end{tabularx}
\end{threeparttable}
\end{table}

\subsection{Rollout Horizon and Solver}
\label{sec:supp_rollout}

Table~\ref{tab:supp_rollout} evaluates how the horizons and solver
used to generate training rollouts affect final quality and cost.
All other RouteUp settings, including 10K untying, are fixed.

\paragraph{Rollout horizon.}
With dopri5 fixed, the default mixture $\mathcal{K}=\{1,2,4,8\}$
improves FID from 29.18 to 28.21 and IS from 50.90 to 51.57
over fixed $K=1$, while increasing the 50K-equivalent training
cost from 6.09 to 6.62 hours.
Fixed $K=1$ provides only short-range alignment, whereas the
mixture also exposes routers to deviations accumulated over
multiple grid intervals. This broader coverage may explain
its better final quality.
Using only $K=8$ or extending the mixture to $\{1,4,16,32\}$
costs more (7.32 and 7.36 hours) but yields worse quality.
Longer rollouts may accumulate larger model errors, making
reference-state routes less suitable as targets for the
displaced states.
Together, these results favor mixed horizons within a moderate
range over using uniformly short or excessively long rollouts.

\begin{table}[t]
\centering
\captionsetup{
  width=\columnwidth,
  justification=justified,
  singlelinecheck=false
}
\caption{\textbf{Rollout horizon and solver on SiT-B.}
FID and IS after 50K continuation steps.
All entries are evaluated using 50K EMA samples, Euler-250,
and CFG$=1.0$.
Train: 50K-update equivalent hours on four GPUs.
Best FID and IS are bold.}
\label{tab:supp_rollout}
\footnotesize
\setlength{\tabcolsep}{3pt}
\renewcommand{\arraystretch}{1.12}

\begin{tabularx}{\columnwidth}{
@{}l*{3}{>{\centering\arraybackslash}X}@{}
}
\toprule
Setting
& FID $\downarrow$
& IS $\uparrow$
& Train (h) \\
\midrule

\multicolumn{4}{@{}l}{\emph{Horizon controls}} \\
\addlinespace[2pt]
Fixed $K=1$
& 29.18 & 50.90 & 6.09 \\
Fixed $K=8$
& 29.98 & 50.41 & 7.32 \\
$\mathcal{K}=\{1,4,16,32\}$
& 32.22 & 47.25 & 7.36 \\

\midrule
\multicolumn{4}{@{}l}{
\emph{Training solver ($\mathcal{K}=\{1,2,4,8\}$)}
} \\
\addlinespace[2pt]
Euler, $K$ steps
& 30.14 & 49.18 & 5.26 \\

\midrule
\rowcolor[gray]{0.93}
\textbf{RouteUp}
& \textbf{28.21} & \textbf{51.57} & 6.62 \\
\bottomrule
\end{tabularx}
\end{table}

\paragraph{Rollout solver.}
With the default horizons, replacing dopri5 with $K$ Euler
steps reduces the 50K-equivalent training cost from 6.62 to
5.26 hours, but increases FID from 28.21 to 30.14 and reduces
IS from 51.57 to 49.18.
The two solvers integrate over the same time interval but
produce different numerical approximations to the trajectory.
Integration error can perturb rollout states and change hard
top-1 expert choices, introducing additional variation into
the alignment supervision.
The adaptive error control in dopri5 may reduce this source
of variation, providing a possible explanation for its quality
gain at higher training cost.
This comparison changes only the training rollout solver;
all quality results use Euler-250 sampling at evaluation.

\subsection{Untying Step}
\label{sec:supp_us}

We vary the release step $U_s$ under a fixed 50K continuation
budget (Tab.~\ref{tab:supp_us}).
Earlier release ($U_s=0$ or 5K) achieves better FID at 30K
than the default 10K schedule, but subsequently regresses:
FID worsens after 30K for $U_s=0$ and after 40K for $U_s=5$K.

We interpret this behavior through premature reinforcement
of routing preferences and simultaneous specialization
across groups.
Earlier release allows G1 to specialize and receive alignment
while G2 is still adapting, potentially reinforcing routes
before meaningful expert differences develop.
Keeping G1 tied and its router frozen until 10K lets G2
specialize first while G1 learns a common function.

Later release leaves less time for G1 specialization:
30K updates for $U_s=20$K and 20K for $U_s=30$K,
versus 40K for the default schedule.
Both later-release variants improve from 30K to 50K.
For $U_s=30$K, FID decreases from 31.03 to 30.44 and
then 29.53, while IS increases from 47.66 to 49.26
and then 50.88.
Thus, its weaker final result reflects slower improvement
within the fixed budget rather than the regression observed
with early release.
We interpret this as insufficient time for G1 specialization.
The default $U_s=10$K achieves the lowest final FID of 28.21;
$U_s=20$K obtains a slightly higher IS (51.65 vs.\ 51.57)
but a higher FID of 28.81.

\begin{table}[t]
\centering
\captionsetup{
  width=\columnwidth,
  justification=justified,
  singlelinecheck=false
}
\caption{\textbf{Untying step $U_s$ on SiT-B.}
FID and IS at 30K, 40K, and 50K continuation steps,
using 50K EMA samples, Euler-250, and CFG$=1.0$.
$U_s=0$ uses routing alignment with G1 experts independent
from initialization.
The gray row denotes RouteUp.
Best 50K values are bold.}
\label{tab:supp_us}
\footnotesize
\setlength{\tabcolsep}{2pt}
\renewcommand{\arraystretch}{1.12}
\begin{tabularx}{\columnwidth}{
@{}l*{6}{>{\centering\arraybackslash}X}@{}
}
\toprule
\multirow{2}{*}{Setting}
& \multicolumn{2}{c}{30K}
& \multicolumn{2}{c}{40K}
& \multicolumn{2}{c}{50K} \\
\cmidrule(lr){2-3}
\cmidrule(lr){4-5}
\cmidrule(lr){6-7}
& FID $\downarrow$ & IS $\uparrow$
& FID $\downarrow$ & IS $\uparrow$
& FID $\downarrow$ & IS $\uparrow$ \\
\midrule
Grouped conv.\ only
& 32.84 & 45.52 & 32.63 & 45.49 & 32.28 & 46.06 \\
$U_s=0$
& 29.26 & 51.17 & 30.43 & 50.35 & 31.67 & 47.98 \\
$U_s=5$K
& 29.60 & 50.23 & 28.37 & 52.77 & 29.50 & 50.30 \\
\rowcolor[gray]{0.93}
$U_s=10$K (\textbf{RouteUp})
& 30.92 & 47.80 & 28.63 & 50.82
& \textbf{28.21} & 51.57 \\
$U_s=20$K
& 31.05 & 48.61 & 29.09 & 51.06
& 28.81 & \textbf{51.65} \\
$U_s=30$K
& 31.03 & 47.66 & 30.44 & 49.26
& 29.53 & 50.88 \\
\bottomrule
\end{tabularx}
\end{table}

\begin{table}[t]
\centering
\captionsetup{
  width=\columnwidth,
  justification=justified,
  singlelinecheck=false
}
\caption{\textbf{Channel partition on SiT-B.}
Results after 50K continuation steps, using 50K EMA samples,
Euler-250, and CFG$=1.0$.
All variants use routing alignment and 10K untying.
Shared score refers to Eq.~\eqref{eq:shared_score}.
The gray row denotes default RouteUp.
Best FID and IS are bold.}
\label{tab:supp_partition}
\footnotesize
\setlength{\tabcolsep}{3pt}
\renewcommand{\arraystretch}{1.12}
\begin{tabularx}{\columnwidth}{
>{\hsize=1.2\hsize\linewidth=\hsize\centering\arraybackslash}X
>{\hsize=1.2\hsize\linewidth=\hsize\centering\arraybackslash}X
>{\hsize=0.8\hsize\linewidth=\hsize\centering\arraybackslash}X
>{\hsize=0.8\hsize\linewidth=\hsize\centering\arraybackslash}X
}
\toprule
Shared selection & Routed grouping
& FID $\downarrow$ & IS $\uparrow$ \\
\midrule
Random & Random
& 31.77 & 49.42 \\
Shared score & Random
& 30.78 & 49.94 \\
\rowcolor[gray]{0.93}
\textbf{Shared score} & \textbf{Temporal centroid}
& \textbf{28.21} & \textbf{51.57} \\
\bottomrule
\end{tabularx}
\end{table}

\begin{table}[t]
\centering
\begin{threeparttable}
\captionsetup{
  width=\columnwidth,
  justification=justified,
  singlelinecheck=false
}
\caption{\textbf{Number of routed groups on SiT-B.}
Results after 50K continuation steps, using 50K EMA samples,
Euler-250, and CFG$=1.0$.
All variants use routing alignment, 10K untying,
and eight experts per group.
Width denotes the intermediate width of each routed expert.
Train: hours on four GPUs, excluding reused pretraining, evaluation,
and inter-stage gaps.
The gray row denotes default RouteUp.
Best FID and IS are bold.}
\label{tab:supp_groups}
\footnotesize
\setlength{\tabcolsep}{3pt}
\renewcommand{\arraystretch}{1.12}
\begin{tabularx}{\columnwidth}{
l*{4}{>{\centering\arraybackslash}X}
}
\toprule
Setting & Width
& FID $\downarrow$ & IS $\uparrow$ & Train (h) \\
\midrule
\rowcolor[gray]{0.93}
$G=2$ (\textbf{RouteUp}) & 768
& \textbf{28.21} & 51.57 & 6.62 \\
$G=4$ & 384
& 28.43 & \textbf{52.55} & 10.89 \\
$G=8$ & 192
& 28.87 & 51.73 & 17.87 \\

\bottomrule
\end{tabularx}
\end{threeparttable}
\end{table}

\begin{table*}[t]
\centering
\captionsetup{
  width=\textwidth,
  justification=justified,
  singlelinecheck=false
}
\caption{\textbf{Shared expert and width allocation on SiT-B.}
Results after 50K continuation steps, using 50K EMA samples,
Euler-250, and CFG$=1.0$.
Widths are specified per expert; each routed group contains
eight experts.
Total parameters are measured after untying.
Best FID and IS are bold.}
\label{tab:supp_shared}
\footnotesize
\setlength{\tabcolsep}{12pt}
\renewcommand{\arraystretch}{1.18}
\begin{tabular}{lccccccc}
\toprule
\multirow{2}{*}{Method}
& \multicolumn{3}{c}{Expert width}
& \multicolumn{2}{c}{Parameters (M)}
& \multicolumn{2}{c}{Generation quality} \\
\cmidrule(lr){2-4}
\cmidrule(lr){5-6}
\cmidrule(lr){7-8}
& Shared & G1 & G2
& Active & Total
& FID $\downarrow$ & IS $\uparrow$ \\
\midrule
No shared expert
& 0 & 1536 & 1536
& 130.7 & 527.3
& 29.01 & 50.62 \\
Equal branch widths
& 1024 & 1024 & 1024
& 130.7 & 395.1
& 30.92 & 49.61 \\
\rowcolor[gray]{0.94}
\textbf{RouteUp}
& 1536 & 768 & 768
& 130.7 & 329.0
& \textbf{28.21} & \textbf{51.57} \\
\bottomrule
\end{tabular}
\end{table*}

\subsection{Channel Partition}
\label{sec:supp_partition_abl}

We compare three channel partitions under the full RouteUp
recipe, keeping routing alignment, 10K untying, and the
remaining training settings fixed.
The controls either randomize both shared-channel selection
and routed-channel grouping, or retain the proposed shared
selection while randomizing only the routed groups.
The default partition combines shared selection based on
Eq.~\eqref{eq:shared_score} with temporal-centroid grouping.

As shown in Tab.~\ref{tab:supp_partition}, the default
partition improves FID from 31.77 to 28.21 and IS from
49.42 to 51.57 compared with the fully random partition.
This comparison supports the proposed partition as a whole
under the full training recipe, jointly evaluating
shared-channel selection and routed-channel grouping.

\subsection{Number of Routed Groups}
\label{sec:supp_groups}

We vary $G\in\{2,4,8\}$ with a shared expert of width 1536
and eight experts per group, each of width $1536/G$.
This keeps the activated FFN width and projection-weight
budget fixed.
The groups covering the same 768 noise-side channels retain
within-group expert sharing and frozen routers until 10K.
We exclude $G=1$ because whole-group sharing would cover
all 1536 routed channels.

As shown in Tab.~\ref{tab:supp_groups}, $G=2$ achieves
the lowest FID, while $G=4$ achieves the highest IS.
Increasing $G$ to eight worsens both metrics relative
to $G=4$.
We believe its narrower, 192-channel experts limit
individual expert specialization under this recipe.

Increasing $G$ entails more expert dispatches and smaller
per-expert GEMMs.
We therefore choose $G=2$ as a trade-off between generation
quality and training cost.

\subsection{Shared Expert and Width Allocation}
\label{sec:supp_shared}

We use two controls to examine the benefit of the shared
branch and the allocation of width between shared and
routed experts.
All variants activate 3072 FFN channels per token, use two
routed groups with eight experts each, and retain the full
RouteUp training recipe, including 10K untying.

First, we remove the shared expert to test whether routing
all FFN channels can match the default architecture.
All channels are sorted by temporal centroid and split into
two groups of width 1536.
This increases total parameters from 329.0M to 527.3M,
but worsens FID from 28.21 to 29.01 and IS from 51.57 to
50.62 (Tab.~\ref{tab:supp_shared}).
Thus, retaining the shared branch gives better quality
with fewer total parameters at the same activated FFN width.

Second, we test whether allocating more width to routed
experts improves performance while retaining a shared branch.
We change the widths of the shared branch, G1, and G2 from
$1536+768+768$ to $1024+1024+1024$.
Total parameters increase to 395.1M while the activated
budget remains 130.7M, but FID and IS worsen to 30.92 and
49.61, respectively.
Both controls increase routed capacity at the expense of
shared capacity, yet neither improves final quality.
A possible explanation is that the shared branch provides
useful common processing across routing choices, which
additional routed capacity does not fully replace under
this continuation budget.
These results favor the default width allocation among
the tested configurations.

% --------------------------------------------------------------------
\section{Routing Analyses}
\label{sec:supp_analysis}

\subsection{Measurement Protocol}
\label{sec:supp_protocol}

The routing statistics in Figs.~\ref{fig:mismatch} and~\ref{fig:routing} of the main paper
are measured in the VAE latent space on validation images.
For an image $x_1$ and noise $x_0$, we construct the reference
state $x_t=(1-t)x_0+t x_1$.
The rollout state $\hat x_t$ starts from the reference state
$K$ grid intervals earlier on the same path and integrates
the model's own velocity with Euler steps up to $t$.
Reference and rollout states share $x_0$ and $x_1$.

\begin{itemize}
\item \emph{State deviation}:
$\lVert\hat x_t-x_t\rVert/\lVert x_t\rVert$,
measuring the discrepancy between the paired input states.

\item \emph{Switch rate}:
the fraction of (token, layer, group) triples whose
top-1 expert differs between $x_t$ and $\hat x_t$.

\item \emph{Routing-induced output change}:
on the rollout state, we compare two forward passes:
one uses the router's own choices, and the other forces
each token to use its reference-state expert at every
routed layer and group.
The difference between the two velocity predictions is
normalized by the norm of the reference-state prediction.
Inputs and weights are identical in the two passes,
isolating the effect of expert assignments.
We refer to the second pass as \emph{route replay}.
\end{itemize}

Switch rate records how often expert choices change;
routing-induced output change quantifies their effect
on the velocity prediction.
This distinction matters because switching between experts
with similar outputs may have little effect on the prediction.
Sec.~\ref{sec:supp_task} further examines the task relevance
of these assignments by measuring flow-matching error
after expert substitutions at reference states.

For comparisons on common states, the evaluated models
receive identical reference and rollout inputs.
In Fig.~\ref{fig:mismatch}(b) and the route-replay experiment,
Dense and MoE instead generate their own rollouts from
the same reference starting states, with measurements
at matched token positions.
Within the MoE replay intervention, the rollout input
and model weights remain fixed; only expert assignments change.

\subsection{Route Replay}
\label{sec:supp_replay}

To test whether routing switches account for the MoE's
excess velocity deviation, we reevaluate its rollout states
while forcing every token to use its reference-state experts
at all routed layers.
The rollout inputs and model weights remain fixed;
only the expert assignments change.
We follow the protocol of Fig.~\ref{fig:mismatch}(b)
with $K=1$, measuring velocity deviation from each model's
reference-state prediction at matched token positions.
Tokens are binned by their original MoE switch counts
across layers and groups, with the bins unchanged after replay.

\begin{figure}[t]
\centering
\includegraphics[width=\columnwidth]{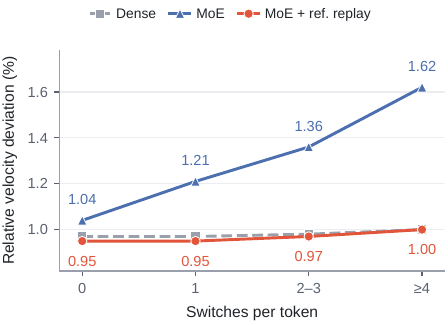}
\caption{\textbf{Reference-route replay.}
Relative velocity deviation from each model's reference-state
prediction on SiT-B (grouped conversion only, 50K; $K=1$).
Replay forces reference-state expert choices on the same
MoE rollout states.
Tokens are binned by their original MoE switches across
layers and groups, pooled over diffusion times;
Dense uses matched token positions on its own rollout.
The four bins contain 72.2\%, 21.1\%, 6.5\%, and 0.3\%
of tokens, respectively.
Results use 1{,}024 validation images separate from
Fig.~\ref{fig:mismatch}(b).}
\label{fig:supp_replay}
\end{figure}

As shown in Fig.~\ref{fig:supp_replay}, the MoE's velocity
deviation increases from 1.04\% to 1.62\% across the four
switch-count bins, while Dense stays within 0.97--1.00\%.
Replaying reference-state expert choices reduces the
MoE's deviation to 0.95--1.00\%, close to Dense in every bin.
This intervention shows that routing switches account
for the excess velocity deviation observed in this diagnostic.

\subsection{Task-Level Cost of Switches}
\label{sec:supp_task}

We examine whether confident reference routes have task relevance.
At positions where reference and rollout expert choices differ,
we substitute the rollout-selected experts on the reference state,
where the target $x_1-x_0$ is known.
We measure the change in flow-matching error,
$\Delta L=\mathcal{L}_{\mathrm{FM}}^{\mathrm{sub}}
-\mathcal{L}_{\mathrm{FM}}^{\mathrm{ref}}$,
so positive values favor the reference choices.

We use the grouped-conversion model after 50K continuation steps,
with EMA weights, $K=4$, and 1,024 images at five diffusion times
$t\approx0.10,0.25,0.50,0.75,0.90$.
For each image and time, we select one layer--group pair containing
both high- and low-confidence switches.
We compare high-confidence, low-confidence, and randomly selected
switch positions, matching the number of substitutions
(at most eight) across the three policies.
The random control samples uniformly from all switch positions
in the same layer--group pair.
Results are averaged over eligible times within each image
and then across images.

\begin{figure}[t]
\centering
\includegraphics[width=\linewidth]{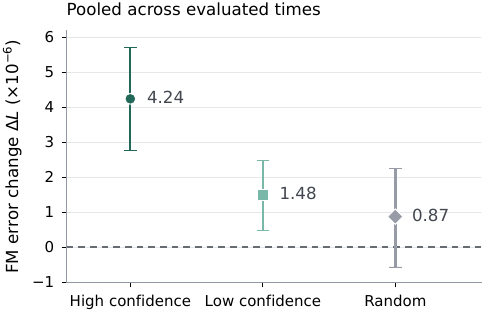}
\caption{\textbf{Task-level cost of routing switches.}
At reference states, we substitute rollout-selected experts
at high-confidence, low-confidence, or randomly selected
switch positions, with matched substitution counts.
Points show the mean change in FM error aggregated over
the five evaluated diffusion times; positive values favor
the reference choices.
Error bars indicate 95\% confidence intervals from an
image-cluster bootstrap.}
\label{fig:supp_task}
\end{figure}

As shown in Fig.~\ref{fig:supp_task}, high-confidence substitutions
increase FM error by $4.24\times10^{-6}$ on average
(95\% CI: $[2.77,5.71]\times10^{-6}$),
compared with $1.48\times10^{-6}$ for low-confidence substitutions
and $0.87\times10^{-6}$ for the random control.
The paired high-minus-low difference is $2.76\times10^{-6}$
(95\% CI: $[1.41,4.18]\times10^{-6}$).
Thus, replacing confident reference choices incurs a larger
average task cost, providing auxiliary evidence for
confidence-based target selection.

\section{Text-to-Image Details}
\label{sec:supp_t2i}

\paragraph{Architecture-specific initialization.}
We adapt channel-response statistics to account for
the operations following each backbone's FFN output
projection.
For PixArt-$\Sigma$~\cite{pixartsigma}, the timestep-dependent output gate
modulates channel contributions, so we measure responses
after this gate.
For i1-1B~\cite{i1}, the post-FFN RMSNorm changes how channel
contributions affect the branch output, so we use its
local Jacobian to estimate first-order channel sensitivity.
Both retain the shared-selection score and
temporal-centroid grouping in Sec.~\ref{app:partition}.
For i1's SwiGLU FFNs, we jointly copy the corresponding
gate and up-projection channels and output-projection columns.
The expert outputs are summed, the original output bias
is added once, and the native RMSNorm is then applied.

\paragraph{Data and training.}
Both models are fine-tuned using the enhanced-prompt,
square-image subset of Fine-T2I~\cite{ma2026fine},
which contains approximately 1.54M synthetic text--image pairs.
We retain the long prompts used to synthesize the images
and resize images to $512\times512$ with bicubic interpolation.
For each base model, Dense-CT and RouteUp use the same data,
optimizer, and training-step budget.
All fine-tuned models are evaluated using EMA weights
with decay 0.999, as also used in UFOGen~\cite{xu2024ufogen}.
RouteUp retains each base model's native training objective
and adds load balancing ($\lambda_{\mathrm{bal}}=0.01$)
and routing alignment ($\lambda_{\mathrm{A}}=0.05$,
computed every four updates), with
$U_s=0.2\,U_{\mathrm{cont}}$. For both T2I models, text conditioning is dropped
independently with probability 0.1 per sample.
The main objective and the reference and rollout
alignment passes share the same dropout decision.
Alignment supervises only this selected conditioning
branch; the additional unconditional branch used for
CFG rollout generation receives no separate alignment term.

\begin{itemize}
\item \emph{PixArt-$\Sigma$}:
We use a global batch size of 1024, CAME with learning
rate $2\times10^{-5}$, and 1{,}000 training steps.
The objective is the native IDDPM $\epsilon$-MSE
with the learned-variance VB term.
Rollout states are generated by the EMA model using
native DPM-Solver++ on a 20-step sampling grid
with CFG 4.5 and $K=1$ throughout.
The router warm-up lasts 20 steps, routing alignment
ramps up over steps 20--100, and $U_s=200$.

\item \emph{i1-1B}:
We use the official 512-resolution checkpoint
(1.312B parameters), Adam with learning rate $10^{-4}$,
a global batch size of 512, and 5{,}000 training steps.
We convert the image-token FFNs of all 29 blocks,
giving 2.68B total and about 1.31B activated parameters.
The objective is the native rectified-flow velocity MSE.
Rollout states are generated by the EMA model using
the native Euler sampler on a 250-step sampling grid
with time shift 0.3 and CFG 12,
cycling $K$ through $(1,2,4,8)$.
The router warm-up lasts 40 steps, routing alignment
ramps up over steps 40--200, and $U_s=1$K.
\end{itemize}

\paragraph{Evaluation.}
For i1, we follow the official protocol: GenEval with
the rewritten long prompts released with i1
(\texttt{complex\_rewrite}), the official Mask2Former
detector and thresholds, four images for each of the
553 prompts, and Euler sampling with 250 steps,
CFG 12, rescaled CFG 1, and time shift 0.3.
For PixArt-$\Sigma$, GenEval uses the DPM solver
with 20 steps, CFG 4.5, and seed 42.
PRISM is judged by Qwen2.5-VL-72B on 700 images and
reports the average of the alignment and aesthetic scores.
DPG uses 1{,}065 prompts.

% \clearpage
\section{Additional Qualitative Results}
\label{sec:supp_qualitative}

\begin{figure*}[p]
    \centering
    \includegraphics[width=0.92\linewidth]
    {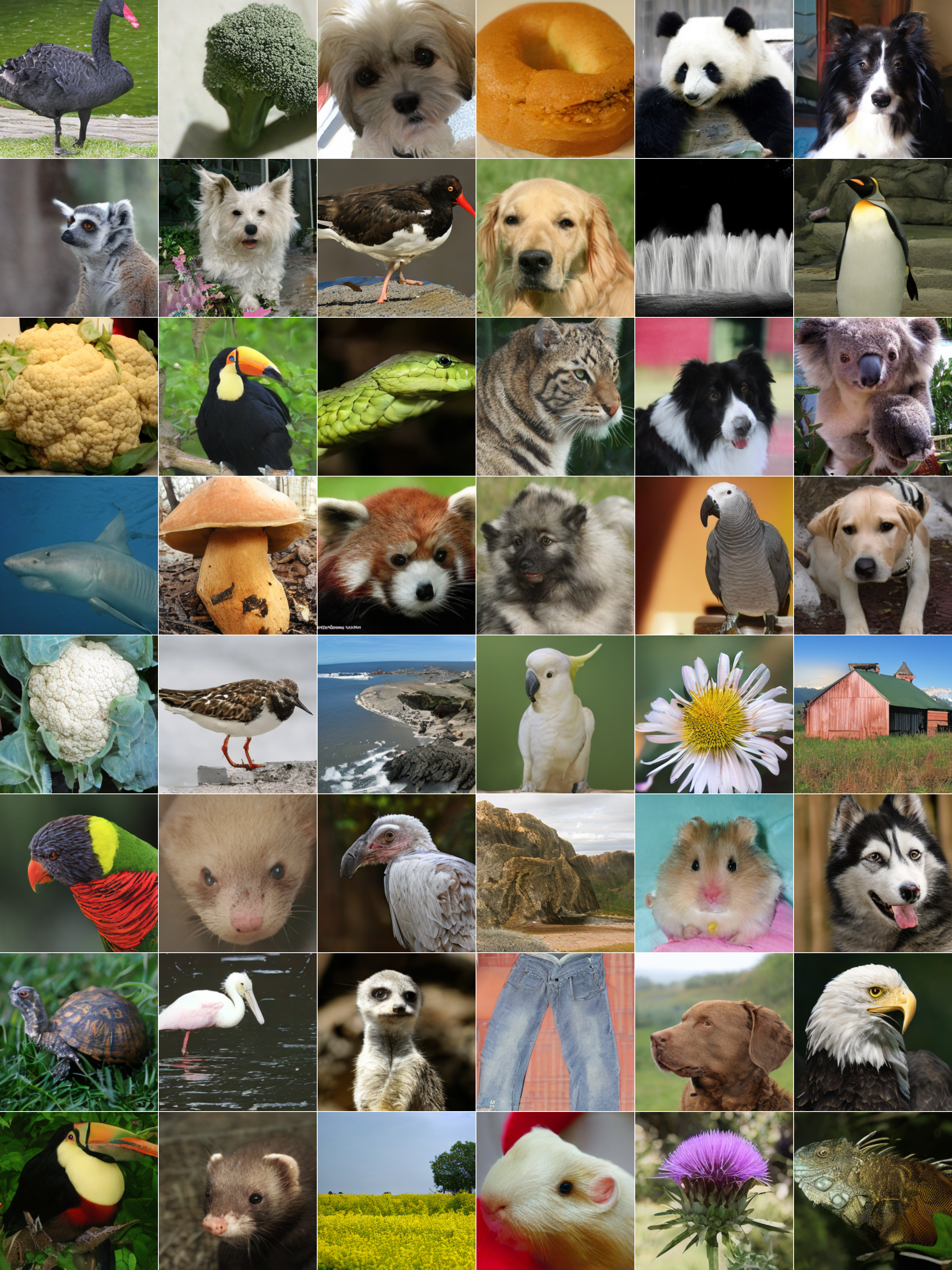}
    \caption{\textbf{Qualitative results of RouteUp on ImageNet (1/3).}
    Class-conditional samples at $256\times256$ with CFG$=1.5$.
    RouteUp is initialized from a 500K-step dense SiT-L
    checkpoint and continued for 50K steps.}
    \label{fig:suppa}
    \vspace{-3mm}
\end{figure*}

\begin{figure*}[p]
    \centering
    \includegraphics[width=0.92\linewidth]
    {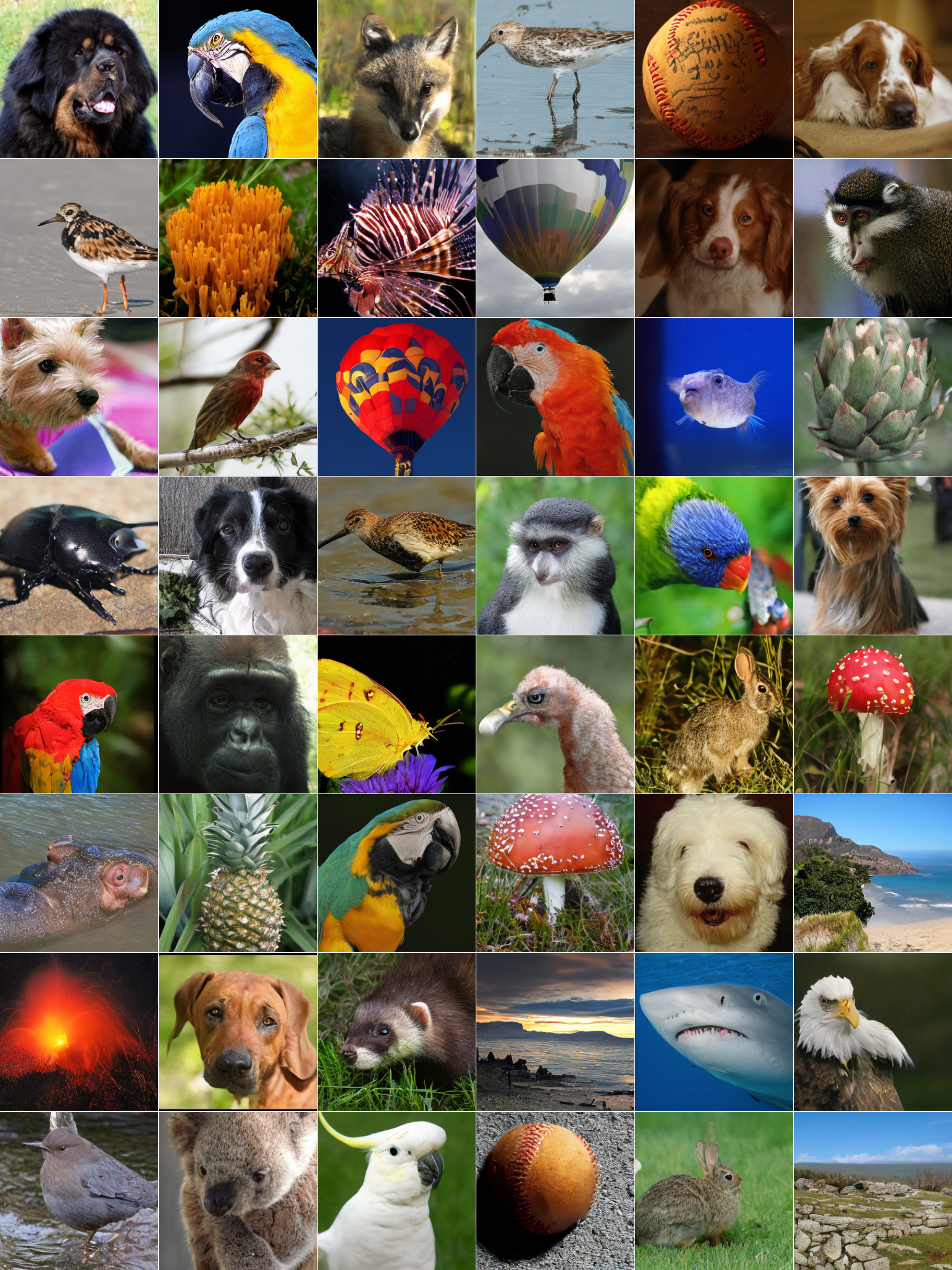}
    \caption{\textbf{Qualitative results of RouteUp on ImageNet (2/3).}
    Class-conditional samples at $256\times256$ with CFG$=1.5$.
    RouteUp is initialized from a 500K-step dense SiT-L
    checkpoint and continued for 50K steps.}
    \label{fig:suppb}
    \vspace{-3mm}
\end{figure*}

\begin{figure*}[p]
    \centering
    \includegraphics[width=0.92\linewidth]
    {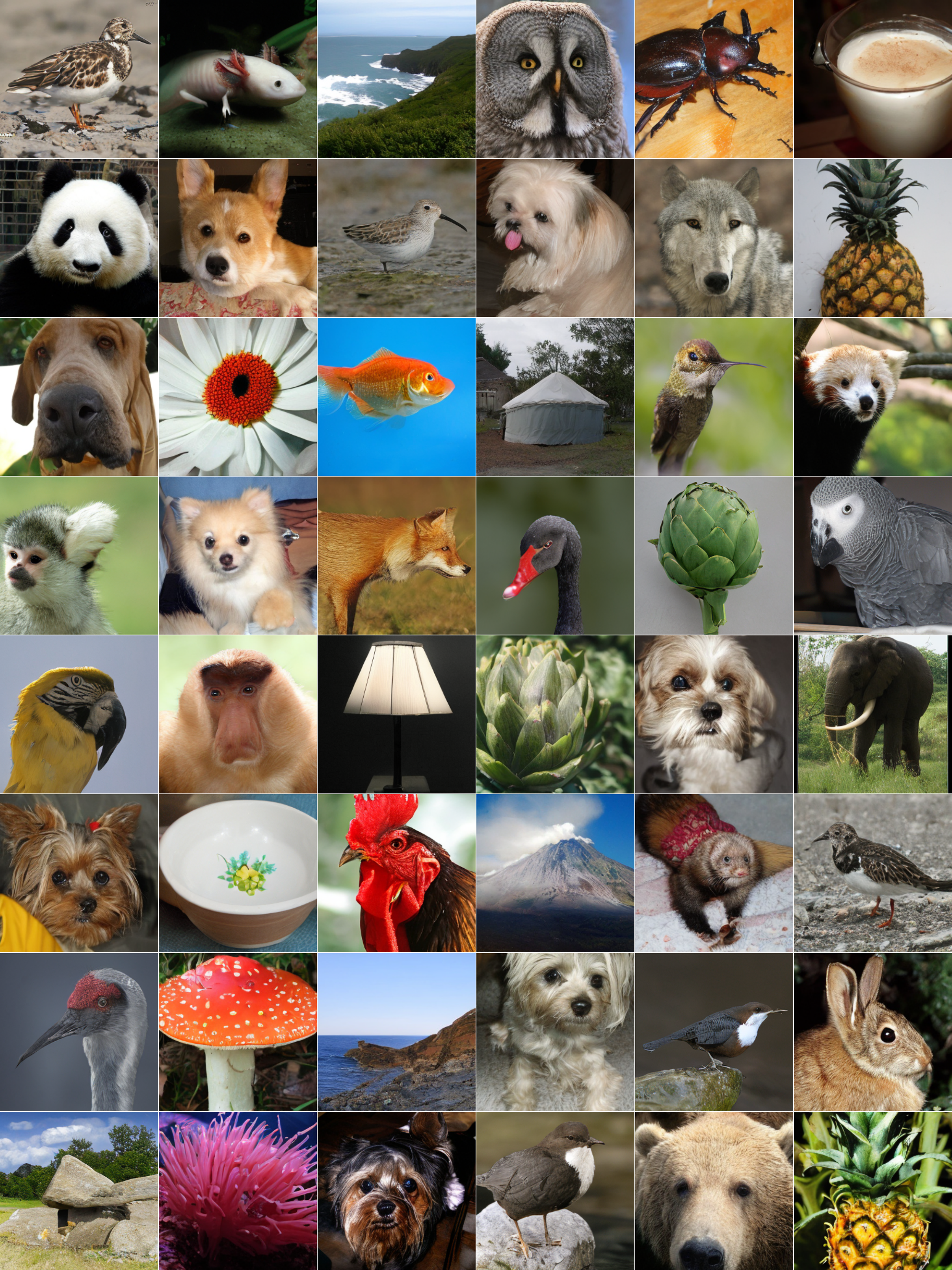}
    \caption{\textbf{Qualitative results of RouteUp on ImageNet (3/3).}
    Class-conditional samples at $256\times256$ with CFG$=1.5$.
    RouteUp is initialized from a 500K-step dense SiT-L
    checkpoint and continued for 50K steps.}
    \label{fig:suppc}
    \vspace{-3mm}
\end{figure*}

\begin{figure*}[p]
    \centering
    \vspace{-3mm}
    \includegraphics[width=0.75\linewidth]{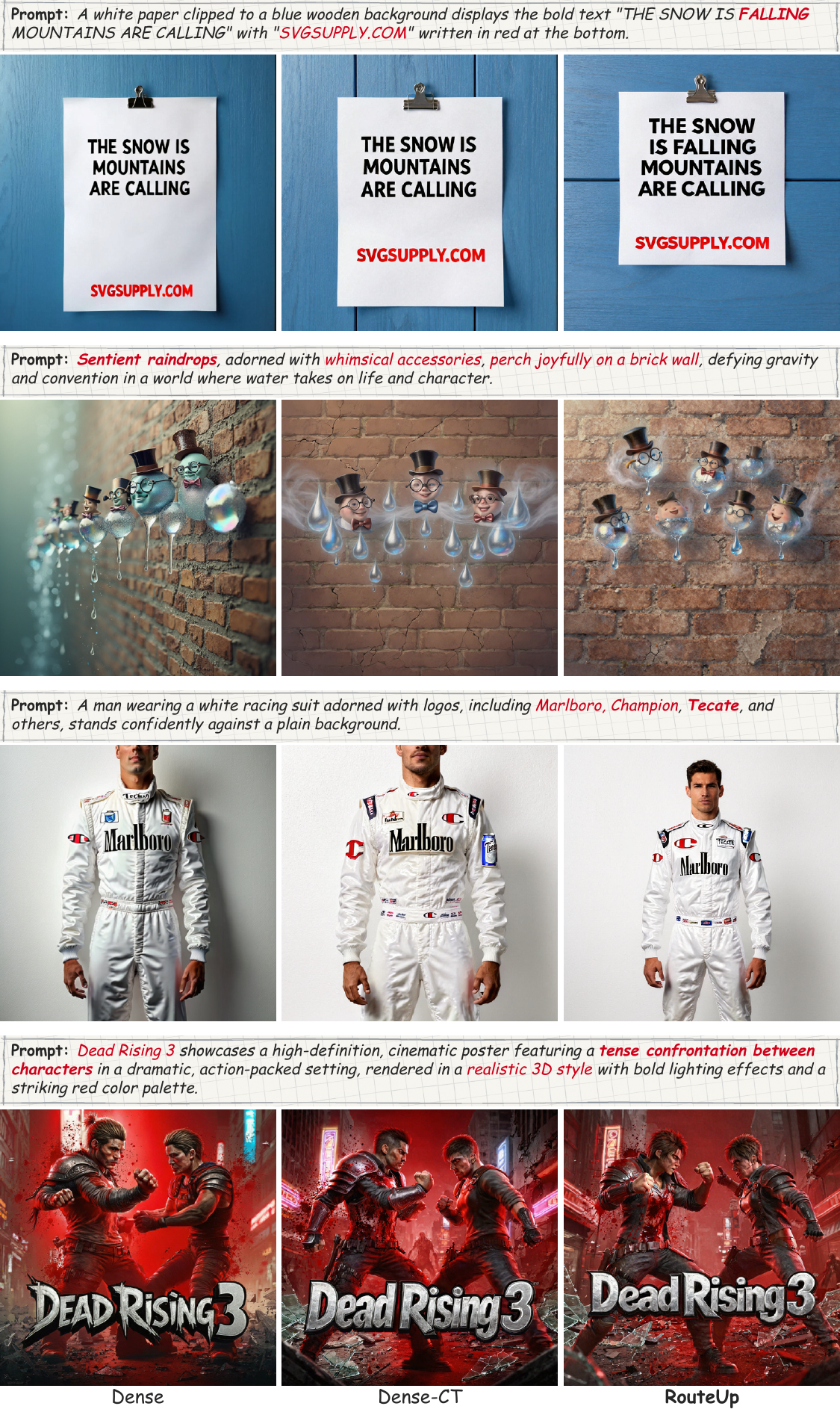}
    \caption{\textbf{Qualitative comparison on PRISM with i1-1B (1/3).}
    Images are generated at $512\times512$.
    Key prompt phrases are highlighted in \textcolor{red}{red}.}
    \label{fig:supp1}
    \vspace{-4mm}
\end{figure*}

\begin{figure*}[p]
    \centering
    \vspace{-3mm}
    \includegraphics[width=0.75\linewidth]{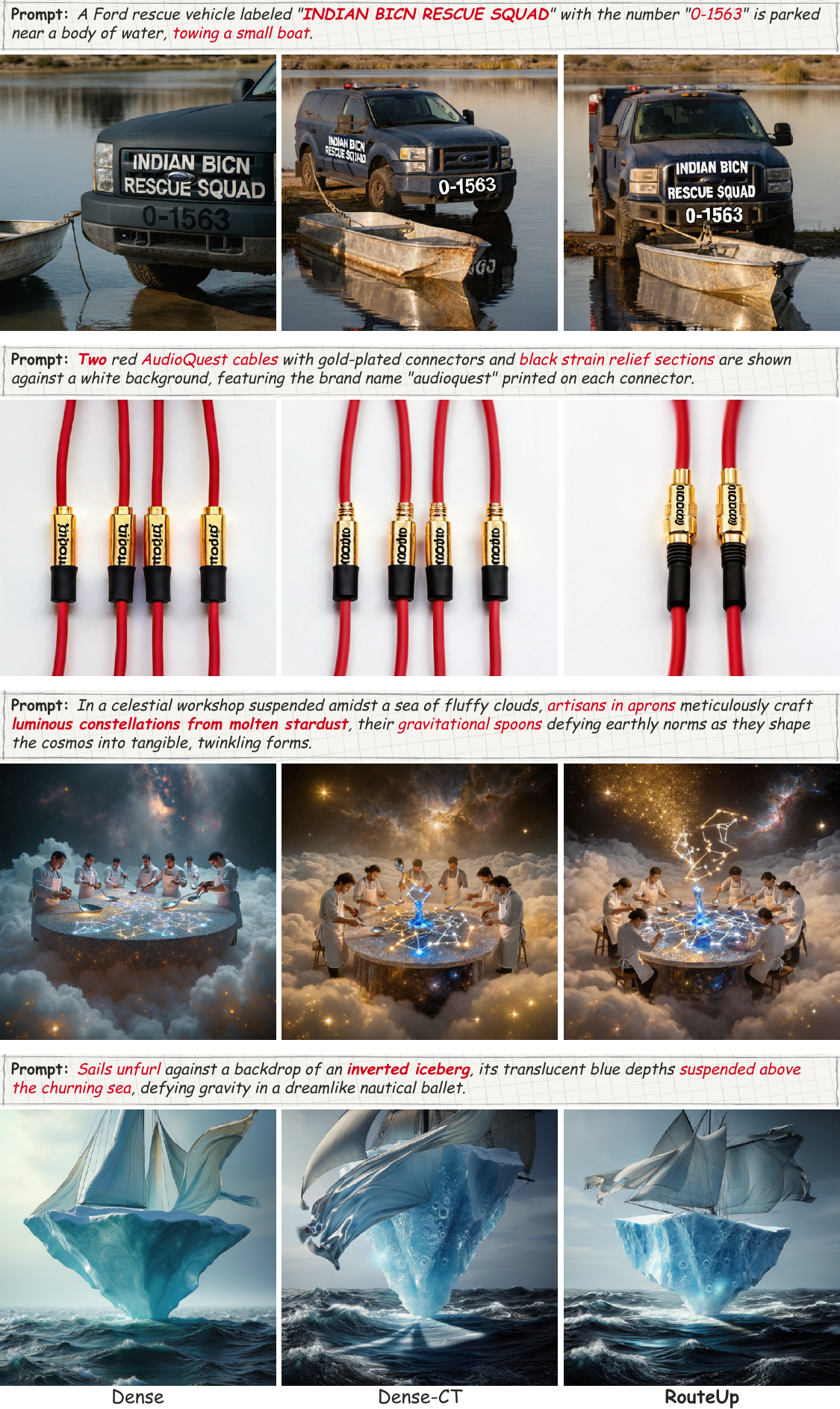}
    \caption{\textbf{Qualitative comparison on PRISM with i1-1B (2/3).}
    Images are generated at $512\times512$.
    Key prompt phrases are highlighted in \textcolor{red}{red}.}
    \label{fig:supp2}
    \vspace{-4mm}
\end{figure*}

\begin{figure*}[p]
    \centering
    \vspace{-3mm}
    \includegraphics[width=0.74\linewidth]{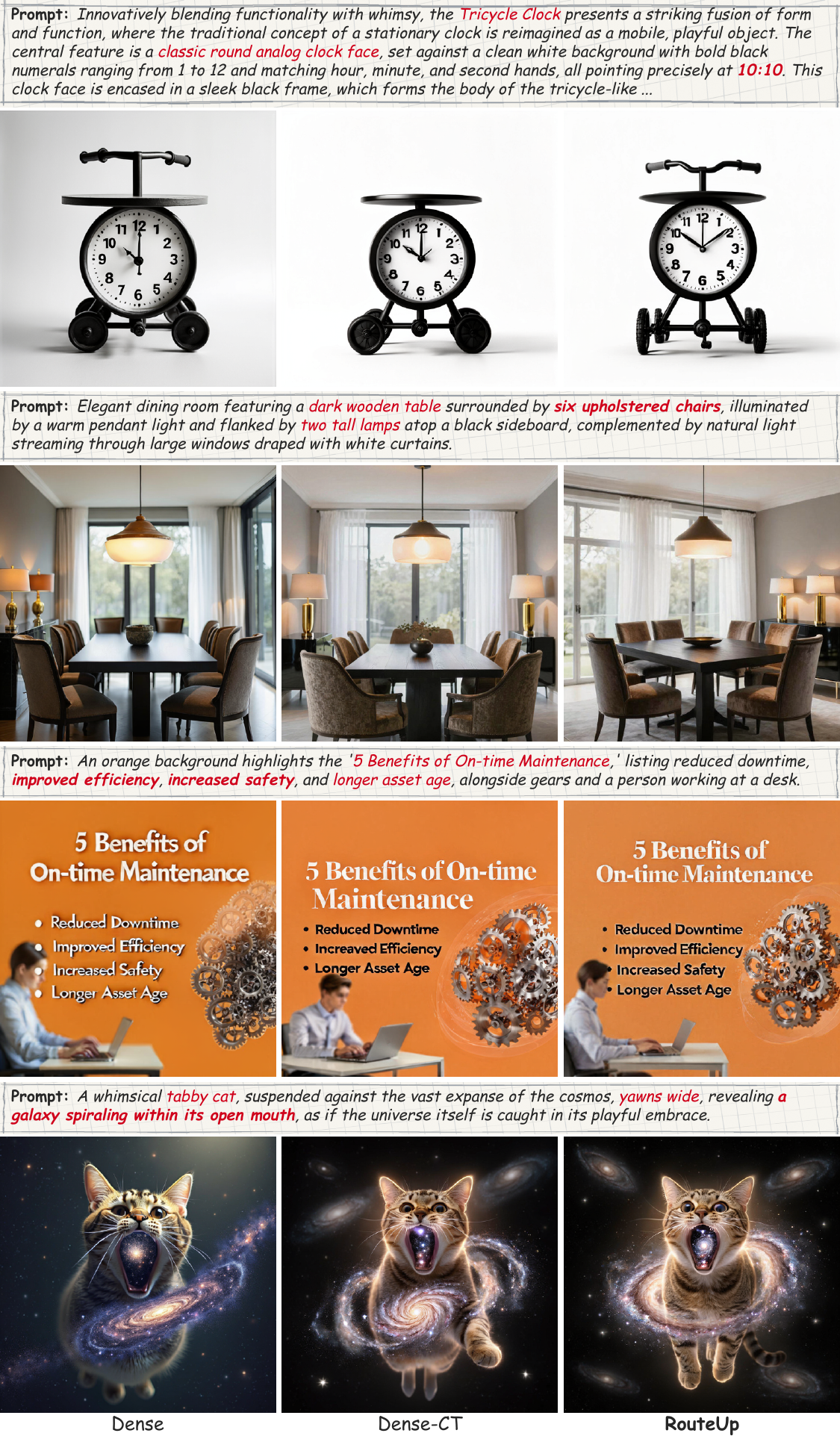}
    \caption{\textbf{Qualitative comparison on PRISM with i1-1B (3/3).}
    Images are generated at $512\times512$.
    Key prompt phrases are highlighted in \textcolor{red}{red}.}
    \label{fig:supp3}
    \vspace{-4mm}
\end{figure*}

\begin{figure*}[p]
    \centering
    \vspace{-3mm}
    \includegraphics[width=0.75\linewidth]{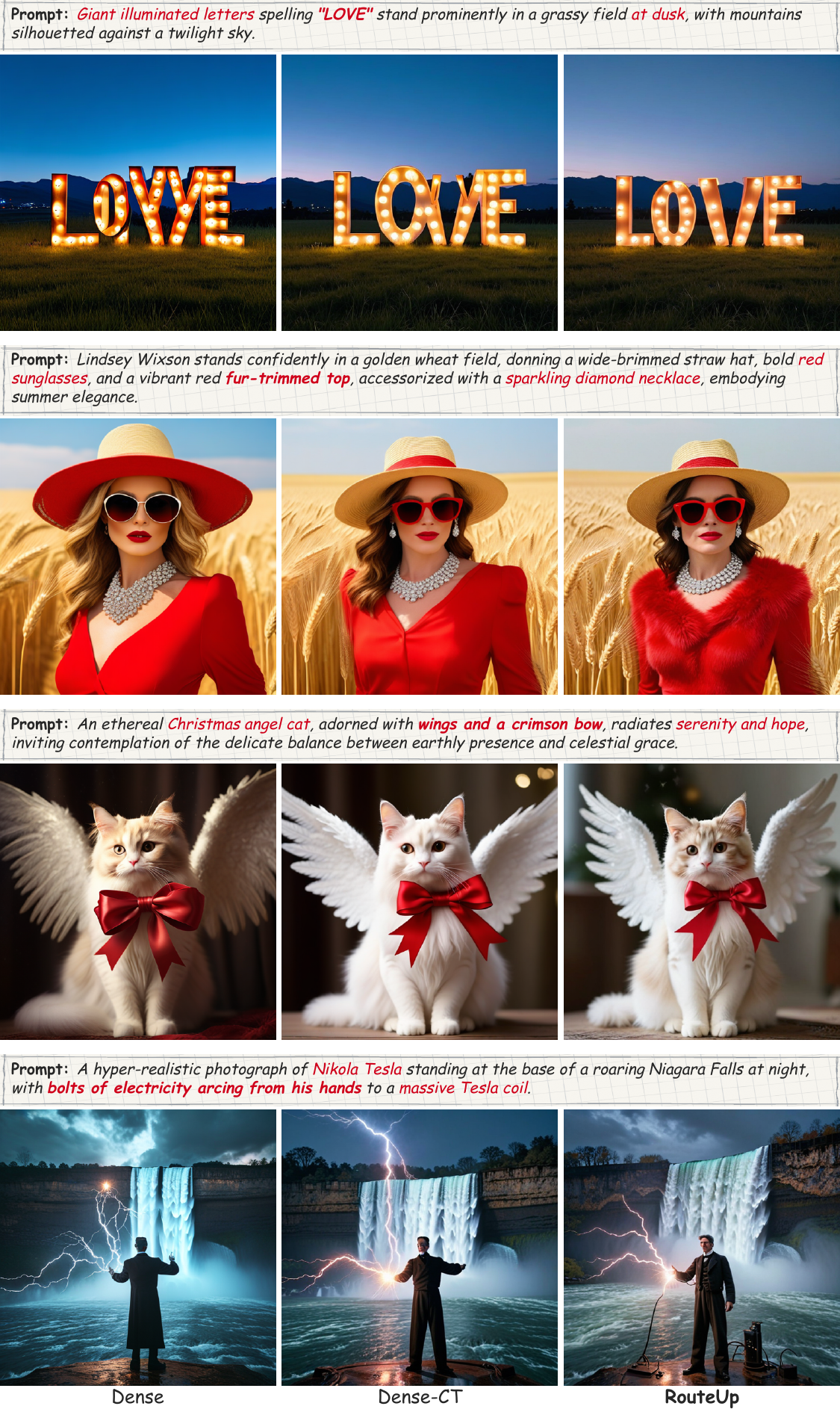}
    \caption{\textbf{Qualitative comparison on PRISM with PixArt-$\Sigma$ (1/3).}
    Images are generated at $512\times512$.
    Key prompt phrases are highlighted in \textcolor{red}{red}.}
    \label{fig:supp4}
    \vspace{-4mm}
\end{figure*}

\begin{figure*}[p]
    \centering
    \vspace{-3mm}
    \includegraphics[width=0.75\linewidth]{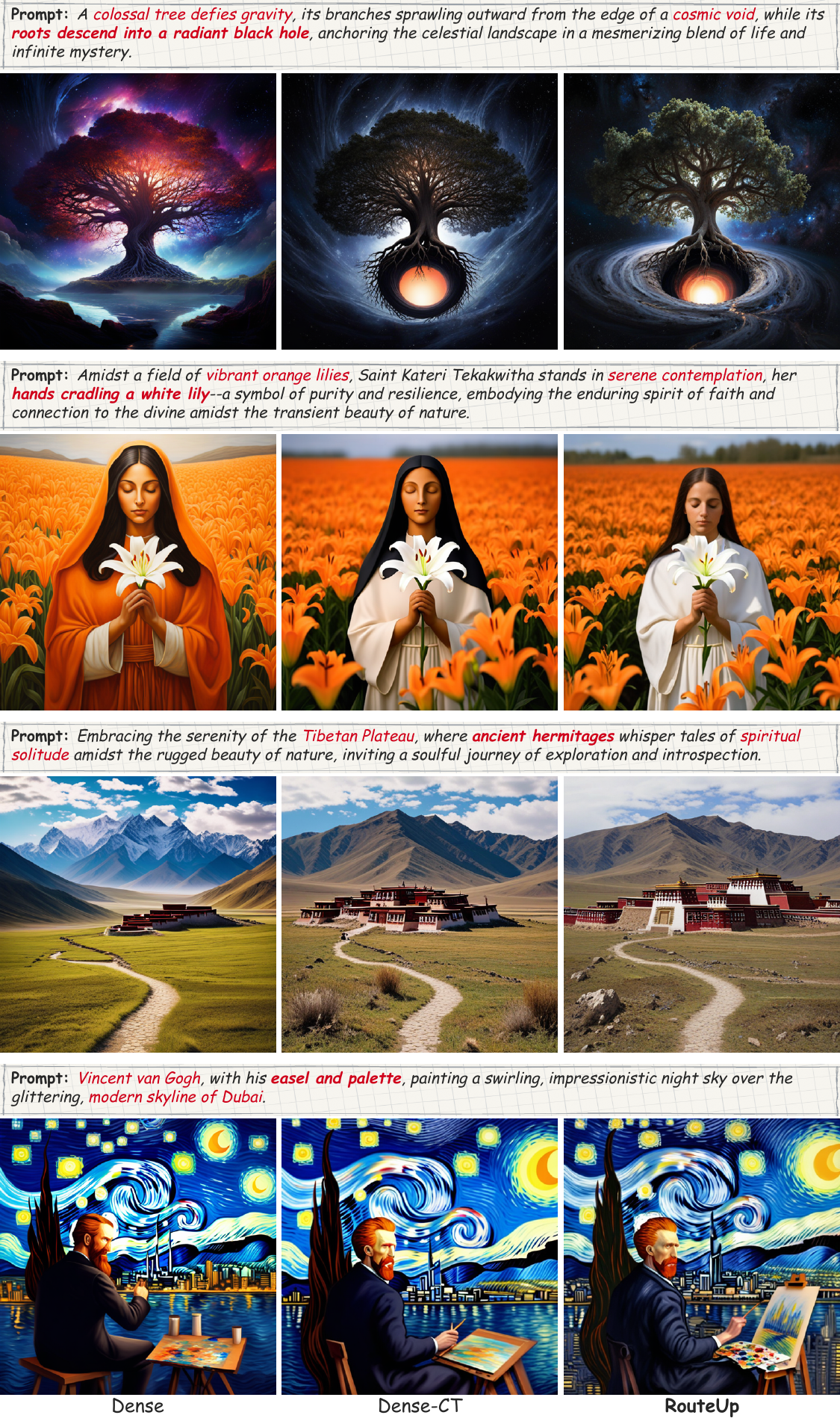}
    \caption{\textbf{Qualitative comparison on PRISM with PixArt-$\Sigma$ (2/3).}
    Images are generated at $512\times512$.
    Key prompt phrases are highlighted in \textcolor{red}{red}.}
    \label{fig:supp5}
    \vspace{-4mm}
\end{figure*}

\begin{figure*}[p]
    \centering
    \vspace{-3mm}
    \includegraphics[width=0.74\linewidth]{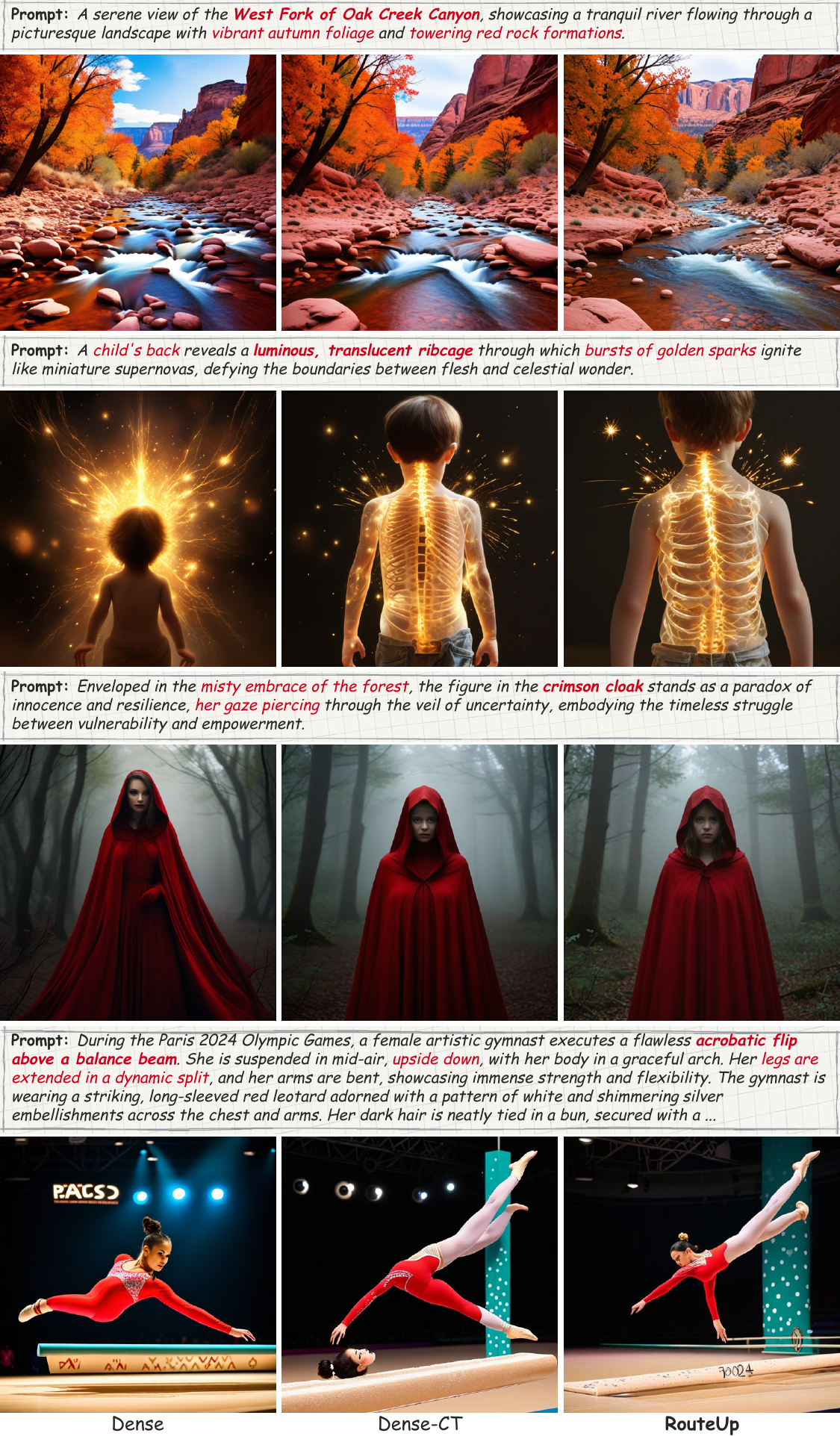}
    \caption{\textbf{Qualitative comparison on PRISM with PixArt-$\Sigma$ (3/3).}
    Images are generated at $512\times512$.
    Key prompt phrases are highlighted in \textcolor{red}{red}.}
    \label{fig:supp6}
    \vspace{-4mm}
\end{figure*}

Figs.~\ref{fig:suppa}--\ref{fig:suppc} show additional
class-conditional ImageNet samples from RouteUp
initialized from SiT-L.
Figs.~\ref{fig:supp1}--\ref{fig:supp3} and
Figs.~\ref{fig:supp4}--\ref{fig:supp6} present qualitative
comparisons on PRISM using i1-1B and PixArt-$\Sigma$,
respectively.
The text-to-image comparisons use the inference settings
described in Sec.~\ref{sec:supp_t2i}, with key prompt
phrases highlighted in red. The figures display the original PRISM prompts, with
ellipses indicating abbreviations for layout.
Generation uses the official rewritten prompts for i1-1B
and the original prompts for PixArt-$\Sigma$, with
tokenizer truncation limits of 256 and 300 tokens,
respectively.
The PRISM examples use the same sampler, step count,
and CFG as the corresponding GenEval evaluations in
Sec.~\ref{sec:supp_t2i}: Euler with 250 steps and CFG~12
for i1-1B, and DPM-Solver++ with 20 steps and CFG~4.5
for PixArt-$\Sigma$.

% ---------------- ImageNet: RouteUp / SiT-L ----------------

% ---------------- PRISM: i1-1B ----------------

% ---------------- PRISM: PixArt-Sigma ----------------

% Flush the remaining supplementary figures.
\clearpage

\end{document}